\documentclass{article} 
\usepackage{iclr2027_conference,times}

\usepackage{amsmath,amsfonts,bm}

\def\eqref#1{equation~\ref{#1}}

\def\1{\bm{1}}

\DeclareMathAlphabet{\mathsfit}{\encodingdefault}{\sfdefault}{m}{sl}
\SetMathAlphabet{\mathsfit}{bold}{\encodingdefault}{\sfdefault}{bx}{n}

\usepackage{hyperref}
\usepackage{url}
\usepackage[normalem]{ulem}
\usepackage{enumitem} 

\usepackage{graphicx}
\usepackage{caption}
\usepackage{booktabs}
\usepackage{pifont}
\usepackage{tabularx}
\usepackage{array}
\usepackage{multirow}
\usepackage{makecell}
\usepackage[table]{xcolor}

\definecolor{bestcolor}{HTML}{D9EAD3}
\definecolor{secondcolor}{HTML}{DDEBF7}
\newcommand{\bestlegend}{\colorbox{bestcolor}{\small \textbf{Best}}}
\newcommand{\secondlegend}{\colorbox{secondcolor}{\small \textbf{Second-best}}}
\newcommand{\bestcell}[1]{\cellcolor{bestcolor}\textbf{#1}}
\newcommand{\secondcell}[1]{\cellcolor{secondcolor}\underline{#1}}
\newcommand{\cmark}{\ding{51}}
\newcommand{\xmark}{\ding{55}}

\title{HandCrafter: Monocular 3D Hand Motion\\
Reconstruction with Multi-View\\
Video Diffusion Priors}

\author{\hfill
Zimu Zhang\textsuperscript{1,}\thanks{Equal Contribution.}\quad
Chenghong Li\textsuperscript{1,}\footnotemark[1]\quad
Ziming Quan\textsuperscript{1}\enspace
Lingwei Dang\textsuperscript{2}\enspace
Wei Min\textsuperscript{3}\enspace
Yebin Liu\textsuperscript{1}\hfill\\[2pt]
\multicolumn{1}{c}{\small
\textsuperscript{1}\,Tsinghua University\quad
\textsuperscript{2}\,South China University of Technology\quad
\textsuperscript{3}\,Shadow AI}\\[2pt]
\makebox[\dimexpr\textwidth-2\tabcolsep\relax]{\url{https://handcrafter-project.github.io/}}
}

\hypersetup{
  hidelinks,
  pdftitle={HandCrafter: Monocular 3D Hand Motion Reconstruction with Multi-View Video Diffusion Priors},
  pdfauthor={Zimu Zhang, Chenghong Li, Ziming Quan, Lingwei Dang, Wei Min, Yebin Liu}
}

\iclrfinalcopy
\begin{document}
\maketitle
\lhead{Preprint} 
\vspace{-0.3in} 

\begingroup
\addtolength{\parskip}{0pt minus 2pt}
\setlength{\intextsep}{14pt plus 2pt minus 2pt}
\begin{figure}[ht]
  \centering
  \captionsetup{skip=6pt}
  \includegraphics[width=0.94\linewidth]{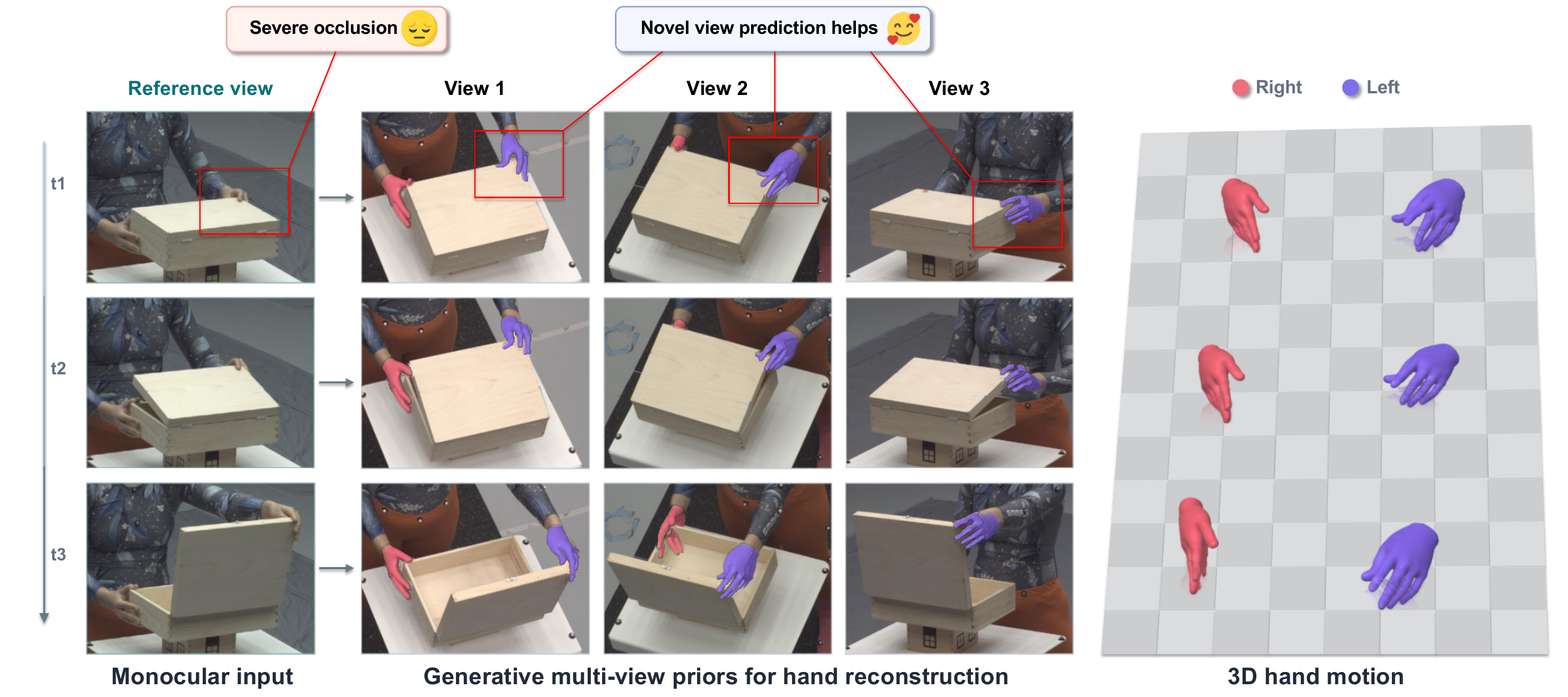}
  \caption{We introduce \textbf{HandCrafter}, a generative multi-view framework for monocular 3D hand motion reconstruction under severe hand-object occlusions. HandCrafter synthesizes complementary viewpoints to provide spatial cues for recovering hidden hand articulations and reconstructs temporally coherent 3D hand motion. The generated views are shown for visualization, while our hand estimator directly exploits the underlying multi-view diffusion representations.}
  \label{fig:teaser}
\end{figure}

\begin{abstract}
Monocular 3D hand motion reconstruction remains challenging in hand-object interaction videos due to persistent occlusions and the resulting spatial ambiguity. We present \textbf{HandCrafter}, a generative multi-view framework that reconstructs 3D hand motion by synthesizing complementary viewpoints from a single monocular video. We first leverage an off-the-shelf geometry foundation model to warp the input video into novel viewpoints, producing incomplete but spatially aligned conditions that are subsequently completed by an adapted video diffusion model. Hand motion is then recovered from the resulting multi-view diffusion representations. Instead of relying on hand detection and cropping, our estimator uses sparse 2D joint anchors for spatial localization and decodes unified MANO parameters from cross-view diffusion representations, enabling crop-free 3D hand motion reconstruction. To mitigate the scarcity of multi-view HOI data, we further mix limited multi-view data with scalable monocular supervision, enabling cross-view and temporal modeling to benefit from a broader training distribution. Extensive experiments demonstrate superior performance under severe occlusions and strong generalization across diverse in-the-wild HOI scenarios.
\end{abstract}

\section{introduction}
3D hand motion reconstruction from monocular videos has long attracted significant attention due to its broad applications in virtual reality, augmented reality, and embodied interaction. \mbox{However, recovering} accurate hand motion remains particularly challenging in monocular hand-object interaction (HOI) videos, where fingers and palms are frequently occluded by manipulated objects. Such occlusions can persist over multiple frames, leaving critical hand articulations unobserved throughout the input sequence. While temporal cues help maintain motion continuity, persistent occlusions limit their ability to resolve the spatial ambiguity of hidden hand structures.

Existing methods have sought to alleviate this ambiguity by introducing increasingly powerful visual and temporal priors. Large-scale image-based models such as HaMeR~\citep{pavlakos2024reconstructing} and WiLoR~\citep{potamias2025wilor} substantially improve in-the-wild hand reconstruction through data and model scaling. Video-based approaches further exploit temporal information to recover coherent hand motion and trajectories; for example, HaWoR~\citep{zhang2025hawor} reconstructs world-space hand motion from egocentric videos, while OmniHands~\citep{lin2026omnihands} models interactive hand motion through 4D temporal reasoning. More recently, ViDiHand~\citep{wang2026surprising} demonstrates that pretrained video diffusion models provide strong representations for hand motion reconstruction. Despite these advances, existing methods primarily infer hand motion from visual and temporal evidence within the observed monocular sequence, without explicitly constructing complementary viewpoints to provide additional spatial cues.

Motivated by this observation, we explore whether synthesized complementary views can provide useful spatial cues for monocular hand motion reconstruction under persistent occlusion. Recent advances in camera-controlled video diffusion~(\citealp{ren2025gen3c}; \citealp{bai2025syncammaster}; \citealp{bai2025recammaster}; \citealp{yu2025trajectorycrafter}) offer a promising solution for generating such views while preserving temporal coherence. Building on this capability, we introduce a multi-view video diffusion prior that leverages 3D geometry estimated by an off-the-shelf foundation model to construct spatially aligned conditions for complementary view synthesis. Rather than decoding the generated multi-view latents into auxiliary images, we directly exploit the spatial and visual cues encoded in these representations as priors to resolve ambiguities in the original viewpoint. Joint reasoning across these multi-view representations enables the reconstruction to leverage both temporal context and complementary spatial information for unified 3D hand motion recovery.

Specifically, we present \textbf{HandCrafter}, a framework that couples multi-view generation with structured hand motion estimation. Given a monocular interaction video, we use an off-the-shelf geometry foundation model to warp the input video to novel viewpoints, producing incomplete but spatially aligned conditions that are completed by an adapted video diffusion model. During the multi-view denoising process, we extract hand features in a feed-forward manner from the multi-view diffusion latent representations, which are subsequently aggregated by our proposed MANO decoder to predict a unified set of bimanual MANO parameters. This design allows generative view completion to provide complementary spatial priors for monocular reconstruction without requiring additional real views at inference time. Quantitative and qualitative results demonstrate that our model is robust to severe occlusions and generalizes well to in-the-wild scenarios.

Our main contributions are as follows:
\begin{itemize}
[itemsep=2pt,topsep=2pt,parsep=0pt, leftmargin=2em]
   \item We introduce, to our knowledge, the first generative multi-view framework for monocular 3D hand motion reconstruction that synthesizes complementary viewpoints through video diffusion and integrates their spatial and visual cues for unified 3D motion recovery.
   \item Instead of relying on detection-based hand crops for MANO estimation, we introduce sparse 2D joint anchors for hand localization and decode unified MANO parameters from cross-view diffusion representations, enabling crop-free 3D hand motion reconstruction.
   \item To alleviate the scarcity of multi-view HOI data, we devise a hybrid training strategy that combines multi-view supervision with scalable monocular degraded-to-clean video pairs, enabling the generative prior and hand estimator to generalize beyond limited multi-view training data.
\end{itemize}
\section{related work}
\noindent\textbf{Monocular 3D Hand Reconstruction.} Monocular 3D hand reconstruction commonly employs parametric models such as MANO~\citep{MANO:SIGGRAPHASIA:2017} to recover hand pose and shape from visual observations. Early efforts improve generalization to in-the-wild interactions by reducing the domain gap between motion capture data and natural images~\citep{boukhayma20193d,moon2023bringing}. HaMeR~\citep{pavlakos2024reconstructing} further improves reconstruction accuracy and robustness by scaling transformer models and training data, while WiLoR~\citep{potamias2025wilor} integrates hand localization and mesh recovery into an end-to-end framework. Beyond per-frame estimation, HMP~\citep{duran2024hmp} introduces a learned generative motion prior to recover temporally consistent hand pose and shape under occlusion. Subsequent approaches combine camera motion estimation with hand reconstruction to recover global trajectories from monocular videos~\citep{yu2025dyn,zhang2025hawor}. Other methods exploit attention mechanisms to aggregate temporal context and model hand relationships for coherent motion recovery~\citep{ye2026predicting,lin2026omnihands}. Our method complements these advances by directly incorporating spatial cues from multi-view video diffusion latents to improve hand motion reconstruction under persistent occlusion.

\noindent\textbf{Generative Priors for Hand Reconstruction.}
Generative modeling enables learning priors over hand geometry and motion for reconstruction under diverse conditioning signals. Early diffusion-based approaches estimate hand poses and meshes through image-conditioned denoising~\citep{li2023diffhand,ivashechkin2023denoising}. The flexibility of conditional generation also supports unified formulations: HHMR~\citep{li2024hhmr} employs a multi-modally controllable graph diffusion model for mesh generation, inpainting, reconstruction, and fitting, while UniHand~\citep{sun2026unihand} brings motion estimation and generation into a shared latent diffusion framework. Beyond visual conditioning, physical motion constraints and affordance-aware interaction descriptions guide diffusion-based refinement of hand motion and poses~\citep{zhang2025diffusion,suzuki2026affordance}. These methods primarily model generative distributions of hand geometry or motion. More recently, ViDiHand~\citep{wang2026surprising} explores a different source of prior knowledge by adapting pretrained video diffusion representations for hand motion reconstruction.

\noindent\textbf{Diffusion Priors for 3D/4D Reconstruction.}
Diffusion models have increasingly served as powerful priors for recovering 3D structure from limited observations, from view-conditioned object reconstruction~\citep{zhou2023sparsefusion,liu2024syncdreamer, wu2025genfusion,chang2026reconviagen} to dynamic scene and human modeling with synthesized multi-view videos~\citep{xie2025sv4d,wu2025cat4d,jin2025diffuman4d,zhi2025mv}. Recent works further strengthen the coupling between generation and geometry. FantasyWorld~\citep{dai2026fantasyworld} jointly models video and 3D structure, while NeoVerse~\citep{yang2026neoverse} combines 4D reconstruction with diffusion-based novel-view generation. Diffusion-based modeling has also been explored for fine-grained 3D hand interaction generation~(\citealp{zhang2025manidext}; \citealp{zhang2026handx}) and HOI reconstruction~(\citealp{chen2026forehoi}; \citealp{dang2026svimo}; \citealp{dang2026harmohoi}).
These advances motivate us to leverage multi-view video diffusion as a spatial prior for 3D hand motion reconstruction.
\section{Method}

\begin{figure}[t]
    \centering
    \includegraphics[width=1\linewidth]{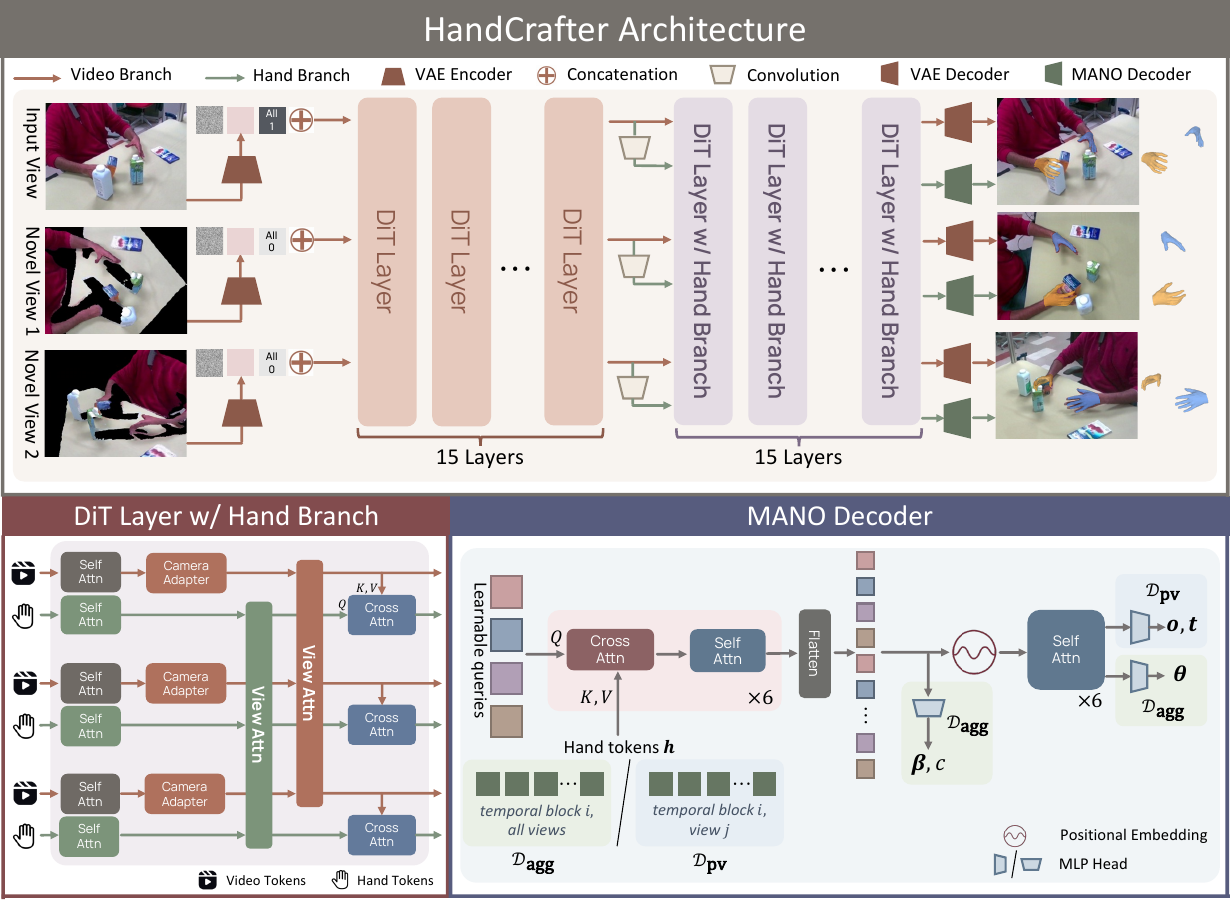}
    \vspace{-5mm}
    \caption{
\textbf{Overview of HandCrafter architecture.}
A multi-view diffusion backbone jointly models the input and complementary
views, while a parallel hand branch extracts cross-view representations for
3D hand motion reconstruction.
The hand branch integrates intra-view, cross-view, and video-to-hand
interactions, and the MANO decoder combines cross-view aggregation
$\mathcal{D}_{\mathrm{agg}}$ with per-view decoding
$\mathcal{D}_{\mathrm{pv}}$ to reconstruct unified 3D hand motion. For clarity, only two novel views are shown.
}
    \label{fig:pipeline}
\end{figure}

\subsection{Overview}
Given a monocular hand-object interaction video $\boldsymbol{V}_0\in\mathbb{R}^{T\times H\times W\times 3}$ and its camera intrinsic matrix $\boldsymbol{I}_0\in\mathbb{R}^{3\times3}$, our goal is to recover the 3D motion of both hands in the camera coordinate system. For each hand, we represent its motion using MANO parameters $\mathcal{M}$, consisting of the hand pose $\boldsymbol{\theta}\in\mathbb{R}^{T\times45}$, global translation $\boldsymbol{t}\in\mathbb{R}^{T\times3}$, global orientation $\boldsymbol{o}\in\mathbb{R}^{T\times3}$, shape parameters $\boldsymbol{\beta}\in\mathbb{R}^{10}$, and a visibility confidence score $c\in[0,1]$ indicating whether the hand is present in the frame.

To address severe occlusions in HOI videos, we present \textbf{HandCrafter}, to our knowledge, the first framework that leverages generative multi-view video priors for 3D hand motion reconstruction. Given $n$ target viewpoints specified by camera intrinsics $\{\boldsymbol{I}_i\}_{i=1}^{n}$ and extrinsics $\{\boldsymbol{E}_i\}_{i=1}^{n}$, where $\boldsymbol{I}_i\in\mathbb{R}^{3\times3}$ and $\boldsymbol{E}_i\in\mathbb{R}^{4\times4}$, HandCrafter synthesizes the complementary videos $\{\boldsymbol{V}_i\}_{i=1}^{n}$ and aggregates visual evidence across the generated viewpoints. The resulting multi-view representation is then decoded in a feed-forward manner to predict the MANO parameters of the left and right hands, ${\mathcal{M}_L,\mathcal{M}_R}$. The reconstructed MANO meshes are geometrically consistent across views, allowing their projections to align with the observed hands in both the original and generated viewpoints.

\subsection{Multi-view HOI Video Generation}
\label{Sec. HOI video gen}
Our multi-view video generator is built upon Wan2.1-T2V-1.3B~\citep{wan2025wan},
a latent video generative model based on a Diffusion Transformer (DiT)~\citep{peebles2023scalable}
and flow matching~\citep{lipman2023flow}.
Given a monocular source-view video $\boldsymbol{V}_0$, we adapt the model
to jointly synthesize videos $\boldsymbol{V}_1,\dots,\boldsymbol{V}_n$
from $n$ novel camera viewpoints.
The resulting multi-view latent representations are subsequently used as
spatial priors for 3D hand motion reconstruction.

\noindent\textbf{Warp Video Condition and Embedding Design.}
We first estimate the depth of the source video using a monocular depth estimation model. Together with the camera intrinsic matrix $\boldsymbol{I}_0$, the estimated depth is back-projected into 3D space to construct a dynamic point cloud
$\boldsymbol{P}\in\mathbb{R}^{T\times N\times3}$,
where $N$ denotes the number of points at each timestamp. We then project $\boldsymbol{P}$ onto each target camera to obtain the corresponding warped videos
$\boldsymbol{W}_1,\dots,\boldsymbol{W}_n$, which provide geometrically aligned but incomplete conditions for novel-view generation.
The source and warped videos are encoded by the pretrained Wan VAE:
\begin{equation}
\boldsymbol{v}=\mathcal{E}(\boldsymbol{V}_0), \qquad
\boldsymbol{w}_i=\mathcal{E}(\boldsymbol{W}_i), \quad i=1,\dots,n,
\end{equation}
where $\boldsymbol{v},\boldsymbol{w}_i\in\mathbb{R}^{t\times h\times w\times d}$,
with $t$, $h$, and $w$ denoting the compressed temporal and spatial dimensions, and $d$ the latent channel dimension.

As illustrated in Figure~\ref{fig:pipeline}, we construct view-specific conditioning for the noisy video latents.
For each novel view, the corresponding warp latent $\boldsymbol{w}_i$ is concatenated with its noisy latent along the channel dimension.
For the source view, we instead concatenate the clean source latent $\boldsymbol{v}$ with its noisy counterpart, using the clean latent as an explicit appearance condition.
To explicitly distinguish the source view from the generated novel views, four additional binary indicator channels are appended to the latent representation. The resulting source- and novel-view embeddings are jointly fed into the video-generation DiT backbone.

\noindent\textbf{Modification of Wan DiT.}
As shown in Figure~\ref{fig:pipeline}, we augment the original Wan DiT with two additional modules, a \emph{Camera Adapter} and \emph{View Attention}. 
The Camera Adapter first encodes the Pl\"ucker embeddings of each camera and injects the resulting camera features into the video generation process through cross-attention.
This provides explicit geometric conditioning for synthesizing the corresponding target viewpoints. To further encourage spatial consistency across the generated views, we introduce View Attention, which allows tokens from different viewpoints at the same timestamp to exchange information. Such cross-view interaction enables the model to jointly reason about complementary observations and maintain coherent spatial structures across views. Except for the newly introduced Camera Adapter and View Attention modules, all remaining components are initialized from the pretrained Wan model.

\subsection{Cross-view Hand Latent Representation}

\begin{figure}
    \centering
    \includegraphics[width=1\linewidth]{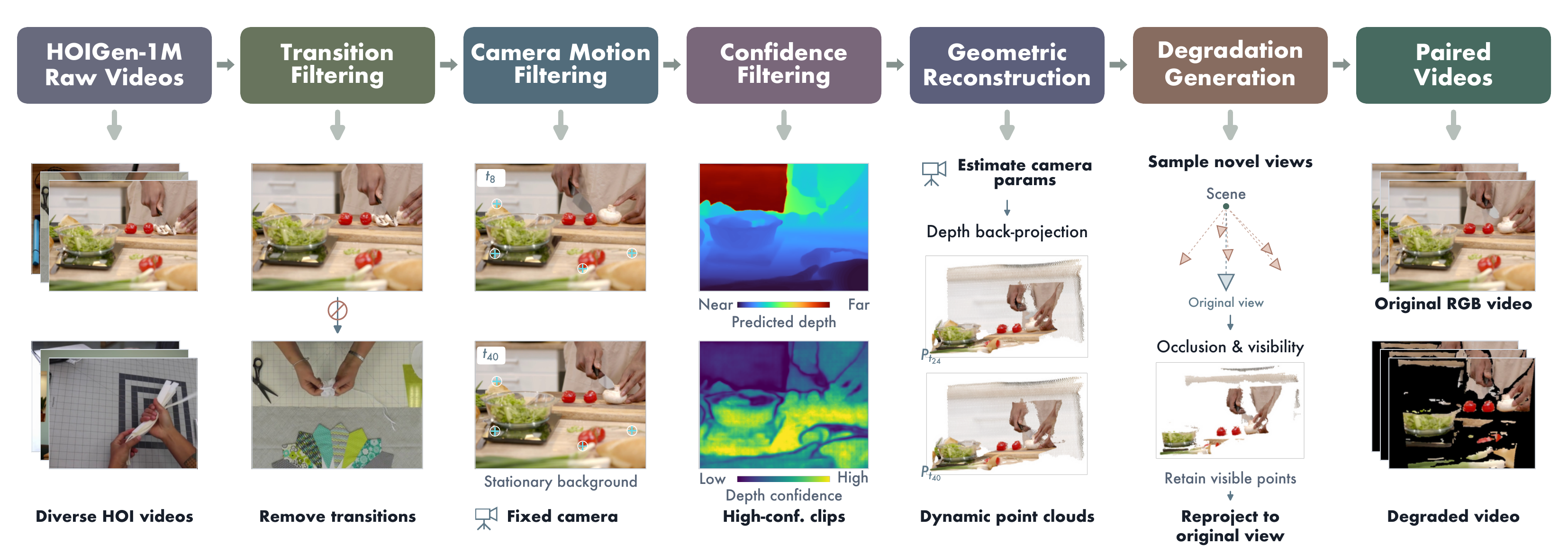}
    \vspace{-6mm}
    \caption{\textbf{HOIGen-1M data processing pipeline.} We first filter monocular HOI videos based on temporal continuity, camera
motion, and geometric confidence to obtain clips suitable for reconstruction.
The retained videos are reconstructed into dynamic point clouds, from which
we sample novel viewpoints and perform visibility filtering.
Visible points are then reprojected to the source view to synthesize degraded
videos, which are paired with the original RGB sequences for
degraded-to-clean supervision. Further details are provided in
Sec.~\ref{supp:hoigen_processing}.}
    \label{fig:hoigen_pipeline}
\end{figure}

To extract hand-centric representations from the multi-view video features, we introduce a parallel hand branch shared across viewpoints. These hand branches progressively construct cross-view hand latent representations for subsequent 3D hand motion decoding. Inspired by FantasyWorld~\citep{dai2026fantasyworld}, we initialize the hand branch from the video tokens at the 15th layer of the DiT backbone. Specifically, the intermediate video features
$\boldsymbol{f}\in\mathbb{R}^{t\times h\times w\times d}$
are copied and spatially compressed through convolutional layers into
$\boldsymbol{f}'\in\mathbb{R}^{t\times m\times d}$,
which initializes the corresponding hand branch, with $m$ denoting the number of hand tokens within each temporal block.

Within each hand-branch layer, the hand tokens first interact within each view via self-attention. We then apply a View Attention block, analogous to that introduced in Sec.~\ref{Sec. HOI video gen}, to facilitate information exchange across viewpoints. Finally, the hand tokens cross-attend to the corresponding video tokens at the end of each layer, continuously extracting and refining hand-relevant cues from the video representations. Through these intra-view, cross-view, and video-to-hand interactions, the hand branch progressively builds a compact cross-view latent representation for subsequent 3D hand motion decoding.

\subsection{Structured Hand Motion Decoding}
\label{sec:hand_decoding}
Our structured hand motion decoder employs two decoders,
$\mathcal{D}_{\mathrm{agg}}$ and $\mathcal{D}_{\mathrm{pv}}$, to recover
MANO parameters from the hand latent representations
(Figure~\ref{fig:pipeline}).
$\mathcal{D}_{\mathrm{agg}}$ aggregates hand tokens across all viewpoints
to predict the hand pose $\boldsymbol{\theta}$, shape $\boldsymbol{\beta}$,
and visibility confidence $c$, while $\mathcal{D}_{\mathrm{pv}}$ operates
on the hand tokens of each viewpoint to estimate the global orientation
$\boldsymbol{o}$ and translation $\boldsymbol{t}$.

Since each temporal latent block in Wan corresponds to four video frames,
we assign two learnable query tokens to each frame, one for each hand side,
resulting in eight queries per temporal block for frame-level motion decoding.
Let $\boldsymbol{h}\in\mathbb{R}^{n\times t\times m\times d}$ denotes the hand
tokens produced by the final hand-branch layer. Within each decoder layer,
the frame-level hand queries first cross-attend to the corresponding
hand-token context and then interact through self-attention. The resulting
queries are flattened along the temporal dimension, augmented with temporal
positional embeddings, and further refined through temporal self-attention
to capture motion dependencies across frames. Finally, separate MLP heads
map the refined query features to the corresponding hand parameters, while
an additional head predicts sparse 2D joint anchors to provide explicit
image-space localization cues without relying on detection-based hand crops.

\subsection{Two-Stage Hybrid Training Strategy}
\label{sec:hybrid_training}
\begin{table*}[t]
    \centering

    \begin{minipage}[c]{0.6\textwidth}
        \centering
        \renewcommand{\arraystretch}{1.1} 
        \resizebox{\linewidth}{!}{
        \begin{tabular}{lcccc}
    \toprule
    \makecell[c]{\textbf{Dataset}}
    & \makecell[c]{\textbf{Clips}}
    & \makecell[c]{\textbf{Views}}
    & \makecell[c]{\textbf{Resolution}}
    & \makecell[c]{\textbf{Hand}\\\textbf{Anno.}} \\
    \midrule

    \multicolumn{5}{l}{\textit{Hand-object interaction datasets}} \\
    DexYCB       & 1,000  & 8     & $640{\times}480$    & \cmark \\
    TACO         & 2,317  & 8     & $4096{\times}3000$  & \cmark \\
    OakInk v2    & 2,754  & 3     & $848{\times}480$    & \cmark \\
    ARCTIC       & 915    & 8     & $2800{\times}2000$  & \cmark \\
    GigaHands    & 1,000  & 8     & $1280{\times}720$   & \cmark \\
    \addlinespace
    \multicolumn{5}{l}{\textit{Video datasets w/o hand annotation}} \\
    SynCamVideo  & 3,401  & 10    & $1280{\times}1280$  & \xmark \\
    HOIGen-1M    & 15,736 & Mono. & $720\text{p}+$      & \xmark \\

    \bottomrule
\end{tabular}
        }
    \end{minipage}
    \hfill
    \begin{minipage}[c]{0.38\textwidth}
        \centering
        \includegraphics[width=0.95\linewidth]{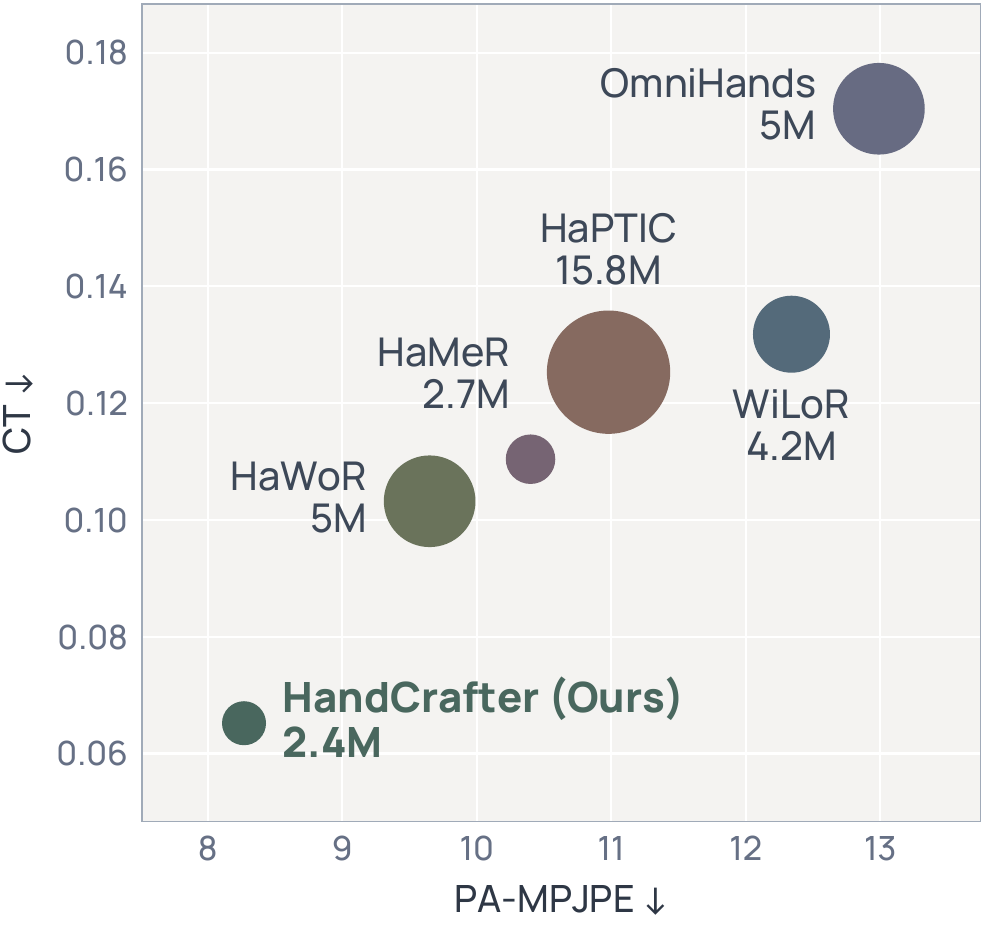}
    \end{minipage}

    \renewcommand{\thefootnote}{\fnsymbol{footnote}}
    \caption[Training data and data-efficiency comparison.]{
        \textbf{Training data and data-efficiency comparison.}
\textbf{Left:} Statistics of our training datasets,
including multi-view HOI datasets and video datasets without hand annotation.
\textbf{Right:} Comparison of training data scale and performance on HO-Cap. HandCrafter achieves lower reconstruction error with substantially less annotated hand data. The size of the circle represents the number of frames used for training.\protect\footnotemark[2]}
    \label{tab:training_dataset}
\end{table*}
\begingroup
\renewcommand{\thefootnote}{\fnsymbol{footnote}}
\renewcommand{\footnotesize}{\scriptsize}
\footnotetext[2]{We include WiLoR's hand-reconstruction training data
in HaWoR's count, as HaWoR uses WiLoR's frozen pretrained backbone.}
\endgroup

Training HandCrafter poses two distinct challenges. First, learning reliable multi-view video generation requires spatial supervision across viewpoints, while existing multi-view HOI datasets are relatively limited in visual diversity. Second, hand motion estimation requires accurate geometric annotations while preserving the generative prior learned by the video backbone. 
We therefore adopt a two-stage training strategy: the first stage trains the multi-view video generator using hybrid multi-view and monocular supervision, while the second stage freezes the video branch and optimizes the hand representation and decoding modules.

\noindent\textbf{Stage I: Hybrid Multi-View Video Generation Training.}
We collect and preprocess five multi-view HOI datasets, including ARCTIC~\citep{fan2023arctic}, DexYCB~\citep{chao2021dexycb}, TACO~\citep{liu2024taco}, OakInk-v2~\citep{zhan2024oakink2},  GigaHands~\citep{fu2025gigahands} and one synthetic multi-view video dataset, SynCamVideo~\citep{bai2025syncammaster}. All sequences are converted into clips of 49 frames at a resolution of $640\times480$. These datasets provide direct cross-view supervision for learning geometrically consistent HOI video generation.

However, multi-view HOI datasets are typically captured in controlled environments, resulting in relatively limited diversity in backgrounds, camera configurations, and interaction patterns. Training solely on such data therefore tends to limit generalization to unconstrained scenarios. In contrast, large-scale monocular HOI videos provide substantially richer visual and motion diversity, but lack paired observations from different viewpoints. To complement the limited diversity of multi-view data, we apply degradation-based supervision to these monocular videos, allowing the model to benefit from a broader training distribution beyond controlled multi-view captures (Sec.~\ref{supp:hoigen_ablation}), following a similar philosophy to NeoVerse~\citep{yang2026neoverse}.

\noindent\textbf{Monocular Video Degradation.} As described in Sec.~\ref{Sec. HOI video gen}, the multi-view generation model is conditioned on the geometrically warped video that inevitably contains missing regions and projection artifacts. Robust recovery from such imperfect conditions is therefore essential for high-quality novel-view synthesis.
We adopt HOIGen-1M~\citep{HOIGen} as the source of scalable monocular HOI videos.
As illustrated in Figure~\ref{fig:hoigen_pipeline}, we apply a dedicated data cleaning and preprocessing pipeline to construct degraded-to-clean video pairs, with details provided in Sec.~\ref{supp:hoigen_processing}. The final mixture of multi-view and monocular training data is summarized in Table~\ref{tab:training_dataset}. During this stage, all parameters of the multi-view video generation model are jointly optimized.

\noindent\textbf{Stage II: Hand Motion Estimation Training.}
After adapting the generative prior, we freeze the video-generation branch and optimize only the hand representation and decoding modules. Training is performed on  the same annotated multi-view HOI datasets using their available hand annotations. Following common practice in 3D hand reconstruction, we supervise the predicted MANO parameters, hand geometry, image-space localization, and visibility using
\begin{equation}
\begin{aligned}
\mathcal{L}_{\mathrm{hand}}
=&\;
\lambda_{\mathrm{pose}}\mathcal{L}_{\mathrm{pose}}
+\lambda_{\mathrm{orient}}\mathcal{L}_{\mathrm{orient}}
+\lambda_{\mathrm{shape}}\mathcal{L}_{\mathrm{shape}}
+\lambda_{\mathrm{joint}}\mathcal{L}_{\mathrm{joint}} \\
&+
\lambda_{\mathrm{proj}}\mathcal{L}_{\mathrm{proj}}
+\lambda_{\mathrm{uv}}\mathcal{L}_{\mathrm{uv}}
+\lambda_{\mathrm{depth}}\mathcal{L}_{\mathrm{depth}}
+\lambda_{\mathrm{conf}}\mathcal{L}_{\mathrm{conf}} .
\end{aligned}
\label{eq:hand_loss}
\end{equation}
Detailed definitions of these loss terms and their weighting coefficients are provided in Sec.~\ref{supp:loss}, with implementation details in Sec.~\ref{supp:implementation details}.

\section{Experiments}
\subsection{Experimental Setup}

\begin{figure}[t]
    \centering
    \includegraphics[width=1\linewidth]{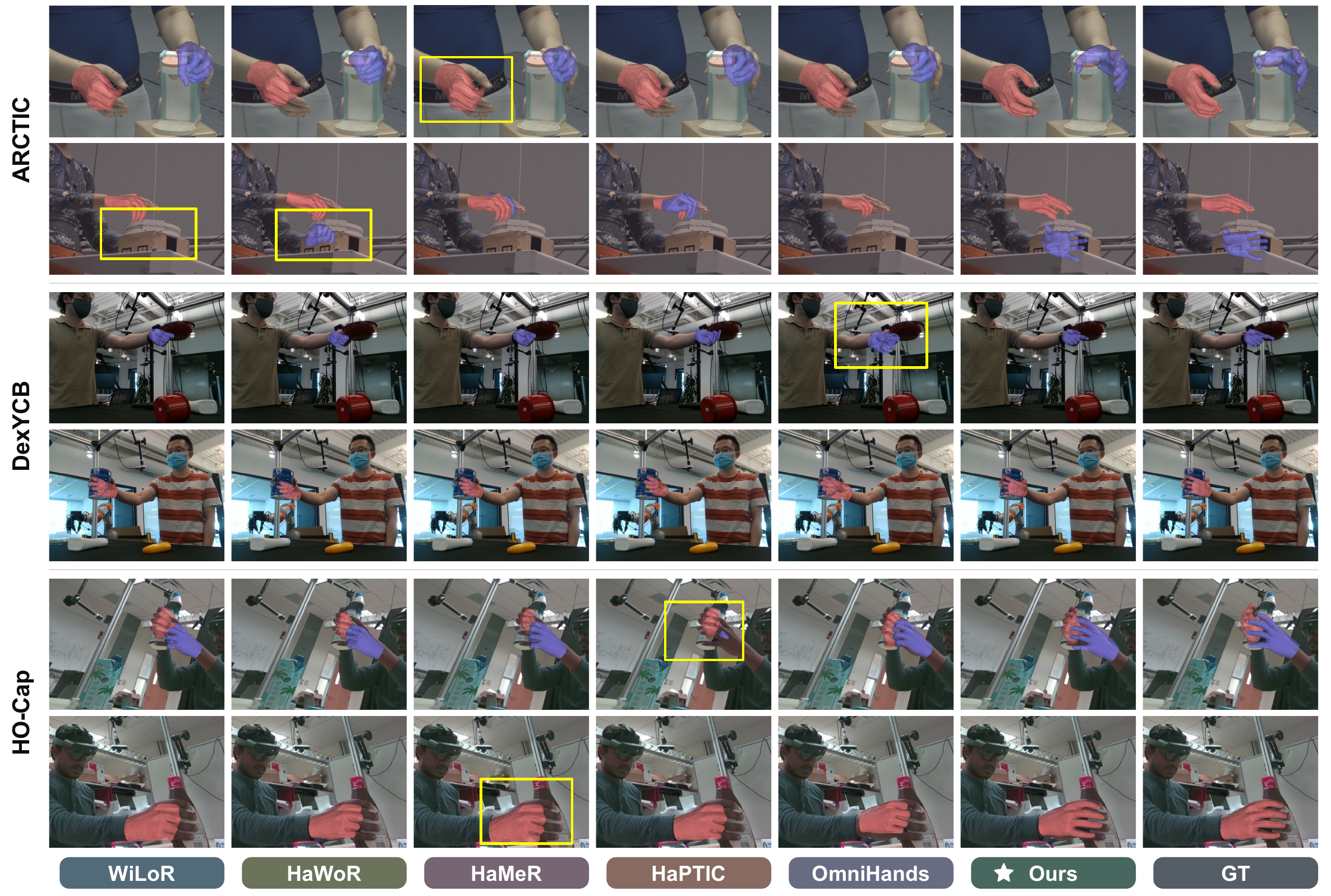}
    \vspace{-3mm}
    \caption{\textbf{Qualitative comparison.} HandCrafter produces more accurate 3D hand reconstruction results under challenging occlusions. Yellow boxes highlight failure cases of other baselines.}
    \label{fig:qualitative_comparison}
\end{figure}
\noindent\textbf{Datasets.}
We evaluate HandCrafter on three hand-object interaction benchmarks:
ARCTIC~\citep{fan2023arctic}, DexYCB~\citep{chao2021dexycb}, and
HO-Cap~\citep{wang2025hocap}.
For ARCTIC and DexYCB, we follow their standard train/test splits. HO-Cap remains unseen during training for all evaluated methods, including HandCrafter, providing a common benchmark for assessing
their generalization to unseen capture settings and interaction distributions. The training data used in our two-stage framework are detailed in
Sec.~\ref{sec:hybrid_training}.

\noindent\textbf{Evaluation Protocols and Metrics.}
We follow the standard evaluation protocols of each benchmark.
We report FAcc and F1 for hand detection performance.
For 3D hand reconstruction, we use MPJPE-p, PA-MPJPE-p, MPVPE-p and PA-MPVPE-p to measure
joint-position accuracy, EPE-p for image-space localization, and GO-p
and CT-p for global orientation and camera-space translation errors,
respectively.

\subsection{Comparison with State-of-the-Art Methods}
\label{sec:sota_comparison}

\noindent\textbf{Baselines.}
We compare HandCrafter with representative state-of-the-art
image- and video-based hand reconstruction methods, including
HaMeR~\citep{pavlakos2024reconstructing}, WiLoR~\citep{potamias2025wilor},
HaWoR~\citep{zhang2025hawor}, HaPTIC~\citep{ye2026predicting}, and
OmniHands~\citep{lin2026omnihands}.
We use the official implementations and pretrained checkpoints whenever available, and evaluate all methods under the same protocols described above. Among the baselines, WiLoR, HaPTIC, and HaWoR use ARCTIC in their training data, while all baselines use DexYCB.

\begin{table*}[t]
    \centering
    \captionsetup{skip=4pt}
    \caption{\textbf{Quantitative comparison.}
We report metrics for hand detection, pose reconstruction, and global
localization. HO-Cap is excluded from training and used solely for
cross-dataset generalization evaluation. Bold and underlining mark the \bestlegend  and \secondlegend
    final results, respectively.}
    \label{tab:main_results}

    \resizebox{\textwidth}{!}{
    \renewcommand{\arraystretch}{1.0}
    \begin{tabular}{@{}c@{\hspace{5pt}}l@{\hspace{7pt}}*{9}{>{\columncolor{white}[\dimexpr\tabcolsep-0.75pt\relax]}c}@{}}
        \toprule

        &
        \multirow{2}{*}{\textbf{Method}}
        & \multicolumn{2}{c}{\textbf{Detection}}
        & \multicolumn{4}{c}{\textbf{Pose Reconstruction}}
        & \multicolumn{3}{c}{\textbf{Localization}} \\

        \cmidrule(lr){3-4}
        \cmidrule(lr){5-8}
        \cmidrule(lr){9-11}

        &
        & \makecell[c]{FAcc $\uparrow$}
        & \makecell[c]{F1 $\uparrow$}
        & \makecell[c]{MPJPE-p $\downarrow$\\(mm)}
        & \makecell[c]{PA-MPJPE-p $\downarrow$\\(mm)}
        & \makecell[c]{MPVPE-p $\downarrow$\\(mm)}
        & \makecell[c]{PA-MPVPE-p $\downarrow$\\(mm)}
        & \makecell[c]{EPE-p $\downarrow$\\(px)}
        & \makecell[c]{GO-p $\downarrow$\\($^\circ$)}
        & \makecell[c]{CT-p $\downarrow$\\(m)} \\
        \midrule

        \multirow{6}{*}{\rotatebox[origin=c]{90}{\textbf{ARCTIC}}}
        & WiLoR
        & 0.7223
        & 0.9204
        & 32.66
        & 23.42
        & 31.52
        & 22.72
        & 122.45
        & 28.35
        & 0.7515 \\

        & HaMeR
        & 0.7966
        & \secondcell{0.9413}
        & 29.30
        & 19.00
        & 28.24
        & 18.43
        & 91.80
        & 25.63
        & 0.6569 \\

        & HaWoR
        & \secondcell{0.8352}
        & 0.9168
        & 35.00
        & 19.18
        & 34.86
        & 18.78
        & \secondcell{86.11}
        & 30.08
        & 0.6137 \\

        & HaPTIC
        & 0.7895
        & 0.9398
        & \secondcell{20.74}
        & \secondcell{17.03}
        & \secondcell{22.21}
        & \secondcell{16.88}
        & 96.12
        & \secondcell{18.94}
        & \secondcell{0.5184} \\

        & OmniHands
        & 0.7581
        & 0.9226
        & 32.85
        & 22.85
        & 31.92
        & 22.17
        & 113.90
        & 28.81
        & 0.7430 \\

        & \textbf{HandCrafter}
        & \bestcell{0.9949}
        & \bestcell{0.9960}
        & \bestcell{14.02}
        & \bestcell{6.57}
        & \bestcell{13.60}
        & \bestcell{6.38}
        & \bestcell{18.16}
        & \bestcell{11.20}
        & \bestcell{0.1593} \\

        \midrule

        \multirow{6}{*}{\rotatebox[origin=c]{90}{\textbf{DexYCB}}}
        & WiLoR
        & \secondcell{0.9417}
        & \bestcell{0.9557}
        & \bestcell{14.02}
        & 10.95
        & \bestcell{14.02}
        & 10.61
        & 32.54
        & 11.79
        & 0.0952 \\

        & HaMeR
        & 0.5556
        & 0.7416
        & 17.47
        & 14.86
        & 17.29
        & 14.37
        & 51.20
        & 15.88
        & 0.1188 \\

        & HaWoR
        & 0.8495
        & 0.8382
        & 15.01
        & \secondcell{8.38}
        & 14.75
        & \secondcell{8.11}
        & \secondcell{28.52}
        & \bestcell{11.28}
        & \secondcell{0.0670} \\

        & HaPTIC
        & 0.6069
        & 0.7628
        & 23.89
        & 21.28
        & 24.37
        & 21.35
        & 84.80
        & 22.51
        & 0.2396 \\

        & OmniHands
        & 0.5727
        & 0.7572
        & 34.99
        & 23.75
        & 33.02
        & 22.82
        & 84.87
        & 30.12
        & 0.2138 \\

        & \textbf{HandCrafter}
        & \bestcell{0.9754}
        & \secondcell{0.9151}
        & \secondcell{14.61}
        & \bestcell{6.74}
        & \secondcell{14.06}
        & \bestcell{6.42}
        & \bestcell{13.56}
        & \secondcell{11.41}
        & \bestcell{0.0430} \\

        \midrule

        \multirow{6}{*}{\rotatebox[origin=c]{90}{\textbf{HO-Cap}}}
        & WiLoR
        & \secondcell{0.9237}
        & \secondcell{0.9695}
        & 21.72
        & 12.34
        & 20.79
        & 11.91
        & 38.22
        & 19.31
        & 0.1318 \\

        & HaMeR
        & 0.8395
        & 0.9408
        & 21.93
        & 10.40
        & 20.97
        & 10.02
        & 26.21
        & 17.22
        & 0.1104 \\

        & HaWoR
        & 0.9063
        & 0.9497
        & 22.98
        & \secondcell{9.65}
        & 21.47
        & \secondcell{8.90}
        & \bestcell{21.98}
        & \secondcell{16.57}
        & \secondcell{0.1032} \\

        & HaPTIC
        & 0.8480
        & 0.9439
        & \bestcell{20.20}
        & 10.98
        & \bestcell{19.26}
        & 10.32
        & 31.16
        & \secondcell{16.57}
        & 0.1253 \\

        & OmniHands
        & 0.8243
        & 0.9311
        & 26.10
        & 12.99
        & 24.48
        & 12.69
        & 35.46
        & 19.67
        & 0.1704 \\

        & \textbf{HandCrafter}
        & \bestcell{0.9670}
        & \bestcell{0.9801}
        & \secondcell{21.09}
        & \bestcell{8.27}
        & \secondcell{20.25}
        & \bestcell{7.97}
        & \secondcell{24.44}
        & \bestcell{15.79}
        & \bestcell{0.0652} \\

        \bottomrule
    \end{tabular}
    }
\end{table*}

\noindent\textbf{Quantitative Results.}
As shown in Table~\ref{tab:main_results}, HandCrafter consistently outperforms existing methods on ARCTIC across
both hand detection and 3D hand estimation metrics.
For \emph{hand detection}, HandCrafter improves FAcc and F1 over existing methods, demonstrating robust detection
under frequent hand-object occlusions.
For \emph{3D hand estimation}, HandCrafter reduces PA-MPJPE-p from the
previous best of 17.03\,mm to 6.57\,mm, while also substantially improving
MPJPE-p. It further achieves consistent improvements in EPE-p, GO-p, and
CT-p, indicating more accurate image-space localization, global orientation,
and camera-space translation.

We attribute these improvements to the complementary spatial cues provided
by the generated viewpoints. By jointly reasoning over cross-view diffusion
representations, HandCrafter can better resolve hand configurations that are
ambiguous or occluded in the original monocular view.

\noindent\textbf{Robustness to Occlusion.}
To assess robustness across occlusion levels, we select ARCTIC clips with light, moderate, and severe occlusion using rule-based methods (Sec.~\ref{supp:occlusion}) from its hand and object annotations. We compare against WiLoR and HaPTIC, both of which also use ARCTIC for training. Table~\ref{tab:occlusion_analysis} shows that their performance degrades markedly as occlusion increases, while HandCrafter remains robust across all three levels.
\subsection{Generalization to In-the-Wild Scenarios}
To evaluate generalization beyond the training datasets, we directly
test HandCrafter on HO-Cap dataset, which is excluded from training. As shown in Table~\ref{tab:main_results}, HandCrafter maintains
strong quantitative performance under this cross-dataset setting,
particularly improving PA-MPJPE-p from the previous best of 9.65\,mm
to 8.27\,mm. The qualitative results in
Figure~\ref{fig:qualitative_comparison} further demonstrate robust hand
reconstruction under changes in capture setup, object appearance, and
interaction distribution.

\noindent\textbf{In-the-Wild Generalization.}
We further evaluate HandCrafter on diverse out-of-distribution Internet HOI videos.
As shown in Figure~\ref{fig:inthewild}, our method recovers plausible
and temporally coherent hand motion across varied objects, backgrounds,
viewpoints, and interaction patterns.
These results demonstrate that the learned multi-view diffusion prior
can provide useful spatial cues beyond the controlled datasets used
during training.

\begin{figure}
    \centering
    \includegraphics[width=1\linewidth]{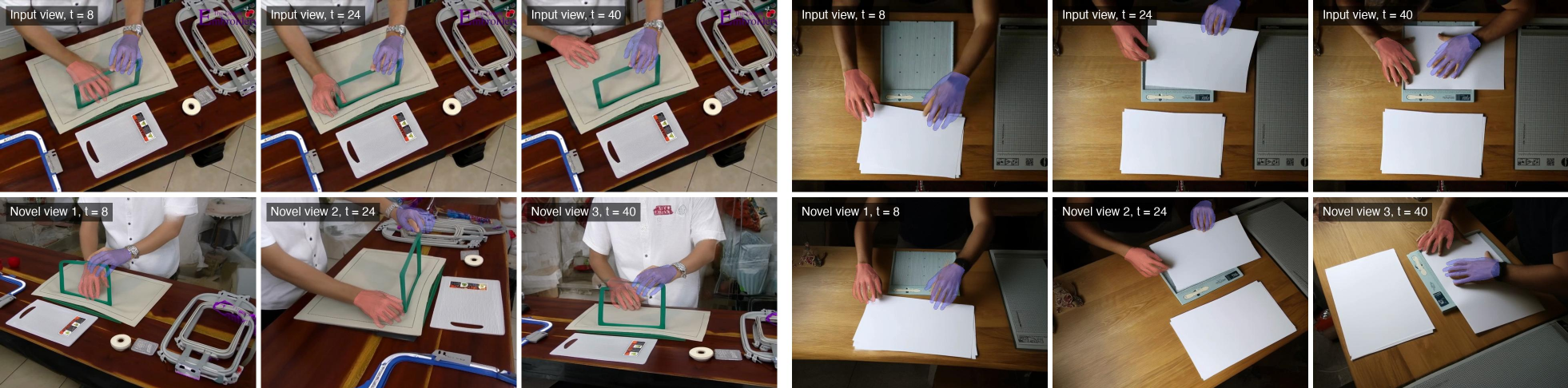}
    \vspace{-5mm}
    \caption{\textbf{Qualitative results on out-of-distribution Internet HOI videos.}
We visualize selected source frames and decoded complementary views with
reconstructed MANO meshes. HandCrafter generalizes to diverse
in-the-wild objects, backgrounds, viewpoints, and interaction patterns while
maintaining coherent multi-view generation.}
    \label{fig:inthewild}
\end{figure}

\subsection{Ablation Studies}
\label{sec:ablation}

\noindent\textbf{Benefits of Multi-View Modeling.}
To assess the value of multi-view modeling, we vary the number of synthesized novel views from zero (monocular input) to four on ARCTIC.
As shown in Table~\ref{tab:mono_multi_ablation}, metrics generally improve with more views, indicating that complementary viewpoints help resolve monocular ambiguities.
The gains diminish as the view count increases, with performance largely saturating at three to four novel views.

\noindent\textbf{Effect of View Attention.}
We next examine the contribution of View Attention to hand motion
estimation by selectively removing the cross-view interaction modules
from the video and hand branches. As shown in
Table~\ref{tab:view_attn_ablation}, using View Attention in both branches
achieves the best performance across all metrics, demonstrating the benefit of cross-view information exchange.

\noindent\textbf{Number of MANO Query Tokens.}
We study the influence of the number of learnable query tokens used for frame-level MANO decoding. Specifically, we vary the number of query tokens among 1, 4, and 8 while keeping all other settings fixed. We retrain all three configurations using the same 20\% subset of the mixed training dataset. As reported in Table~\ref{tab:query_token_ablation}, 8 queries achieves the best performance.

\begin{table*}[htbp]
    \centering
    \captionsetup{justification=raggedright,singlelinecheck=false}

    \begin{minipage}[t]{0.49\textwidth}
        \centering
        \vspace{0pt}
        \caption{\textbf{Performance under different occlusion levels on ARCTIC.}}
        \vspace{-2mm}
        \label{tab:occlusion_analysis}
        \setlength{\tabcolsep}{4pt}
        \renewcommand{\arraystretch}{1.3}

        \resizebox{\linewidth}{!}{%
        \begin{tabular}{lcccccc}
            \toprule
            \multirow{2}{*}{Method}
            & \multicolumn{2}{c}{Light}
            & \multicolumn{2}{c}{Moderate}
            & \multicolumn{2}{c}{Severe} \\
            \cmidrule(lr){2-3}
            \cmidrule(lr){4-5}
            \cmidrule(lr){6-7}
            & F1 $\uparrow$ & MPJPE-p $\downarrow$
            & F1 $\uparrow$ & MPJPE-p $\downarrow$
            & F1 $\uparrow$ & MPJPE-p $\downarrow$ \\
            \midrule
            WiLoR
            & 0.9800 & 20.85
            & 0.8750 & 40.85
            & 0.7157 & 68.89 \\

            HaPTIC
            & 0.9914 & 9.72
            & 0.9235 & 24.18
            & 0.7698 & 55.49 \\

            \textbf{HandCrafter}
            & \textbf{0.9998} & \textbf{9.57}
            & \textbf{0.9999} & \textbf{11.65}
            & \textbf{0.9976} & \textbf{11.21} \\
            \bottomrule
        \end{tabular}%
        }
    \end{minipage}
    \hfill
    \begin{minipage}[t]{0.49\textwidth}
        \centering
        \vspace{0pt}
        \caption{\textbf{Ablation on the number of novel views on ARCTIC.}}
        \vspace{-2mm}
        \label{tab:mono_multi_ablation}
        \setlength{\tabcolsep}{6pt}
        \renewcommand{\arraystretch}{1.2}

        \resizebox{\linewidth}{!}{%
        \begin{tabular}{>{\centering\arraybackslash}p{72pt}ccccc}
            \toprule
            \# Novel Views
            & MPJPE-p $\downarrow$
            & PA-MPJPE-p $\downarrow$
            & EPE-p $\downarrow$
            & GO-p $\downarrow$
            & CT-p $\downarrow$ \\
            \midrule

            Mono
            & 14.70
            & 6.59
            & 15.36
            & 11.14
            & 0.2383 \\

            1
            & 12.49
            & 5.82
            & 13.88
            & 9.62
            & 0.1762 \\

            2
            & 11.80
            & 5.62
            & 13.43
            & 9.08
            & 0.1650 \\

            3
            & 11.45
            & 5.53
            & \textbf{13.13}
            & \textbf{8.78}
            & 0.1554 \\

            4
            & \textbf{11.45}
            & \textbf{5.47}
            & 13.32
            & 8.90
            & \textbf{0.1505} \\

            \bottomrule
        \end{tabular}%
        }
    \end{minipage}

    \par\vspace{4mm}
    \noindent
    \begin{minipage}[t]{0.49\textwidth}
        \centering
        \vspace{0pt}
        \caption{\textbf{Ablation study on View Attention on ARCTIC.}}
        \vspace{-2mm}
        \label{tab:view_attn_ablation}
        \setlength{\tabcolsep}{3pt}
        \renewcommand{\arraystretch}{1.3}

        \resizebox{\linewidth}{!}{%
        \begin{tabular}{lccccc}
            \toprule
            Method
            & MPJPE-p $\downarrow$
            & PA-MPJPE-p $\downarrow$
            & EPE-p $\downarrow$
            & GO-p $\downarrow$
            & CT-p $\downarrow$ \\
            \midrule
            w/o ViewAttn
            & 27.76
            & 10.45
            & 34.88
            & 25.00
            & 0.2582 \\

            Hand ViewAttn
            & 22.25
            & 8.67
            & 30.88
            & 18.54
            & 0.2832 \\

            Video ViewAttn
            & 20.70
            & 7.32
            & 22.30
            & 18.79
            & 0.1853 \\

            \textbf{Video + Hand ViewAttn}
            & \textbf{14.02}
            & \textbf{6.57}
            & \textbf{18.16}
            & \textbf{11.20}
            & \textbf{0.1593} \\
            \bottomrule
        \end{tabular}%
        }
    \end{minipage}
    \hfill
    \begin{minipage}[t]{0.49\textwidth}
        \centering
        \vspace{0pt}
        \caption{\textbf{Ablation on the number of MANO query tokens on ARCTIC.}}
        \vspace{-2mm}
        \label{tab:query_token_ablation}
        \setlength{\tabcolsep}{6pt}
        \renewcommand{\arraystretch}{1.65}

        \resizebox{\linewidth}{!}{%
        \begin{tabular}{>{\centering\arraybackslash}p{72pt}ccccc}
            \toprule
            \# Query Tokens
            & MPJPE-p $\downarrow$
            & PA-MPJPE-p $\downarrow$
            & EPE-p $\downarrow$
            & GO-p $\downarrow$
            & CT-p $\downarrow$ \\
            \midrule

            1
            & 45.02
            & 18.44
            & 71.31
            & 38.92
            & 0.7124 \\

            4
            & 38.98
            & 15.93
            & 58.21
            & 31.96
            & 0.4972 \\

            \textbf{8}
            & \textbf{35.40}
            & \textbf{15.80}
            & \textbf{50.58}
            & \textbf{27.11}
            & \textbf{0.3943} \\

            \bottomrule
        \end{tabular}%
        }
    \end{minipage}

\end{table*}

\section{conclusion}

We presented HandCrafter, a generative multi-view framework for monocular
3D hand motion reconstruction under severe hand-object occlusions.
By synthesizing complementary viewpoints and directly exploiting cross-view
diffusion representations, HandCrafter provides spatial cues for
resolving monocular ambiguities. We further introduce a structured decoder
for crop-free MANO estimation and a two-stage hybrid training strategy combining multi-view supervision with scalable monocular HOI videos.
Extensive experiments demonstrate accurate reconstruction under challenging
occlusions and strong generalization across diverse datasets and in-the-wild
HOI scenarios.

\noindent\textbf{Limitations and future work.}
Our current framework is designed for videos with limited camera motion and
is therefore less effective for videos with substantial viewpoint changes,
such as egocentric sequences, where reliable multi-view synthesis becomes
challenging. Handling large camera motion and extending the framework to
egocentric settings are promising directions for future work.

\clearpage
\endgroup

\bibliography{reference}
\bibliographystyle{iclr2027_conference}

\appendix
\section{Appendix}
\subsection{Training Objectives}
\label{supp:loss}

We provide detailed definitions of the individual loss terms in the
overall hand reconstruction objective introduced in
Eq.~\ref{eq:hand_loss}.
For simplicity, we describe the regression losses for a single hand in
one video and omit the sample and hand-side indices. Let $T$ and $N$
denote the number of frames and viewpoints, respectively. We use
$\widehat{\cdot}$ and $(\cdot)^\star$ to denote predicted and
ground-truth quantities. As described in Sec.~\ref{sec:hand_decoding},
all viewpoints share the MANO shape parameters $\boldsymbol{\beta}$ and
the frame-wise local hand pose $\boldsymbol{\theta}$, whereas the global
orientation $\boldsymbol{o}$ and translation $\boldsymbol{t}$ are
estimated for each viewpoint and frame.

\subsubsection{MANO Parameter and Geometry Supervision}

\noindent\textbf{Local pose loss.}
We supervise the local rotations of the 15 non-root MANO joints. Let
$R_{tk}\in\mathrm{SO}(3)$ denote the local rotation matrix of joint $k$
at frame $t$. After converting the predicted 6D rotation representation
to a rotation matrix, we compute the mean squared error over matrix
elements:
\begin{equation}
\mathcal{L}_{\mathrm{pose}}
=
\frac{1}{9T\cdot 15}
\sum_{t=1}^{T}\sum_{k=1}^{15}
\left\|
\widehat{R}_{tk}-R_{tk}^{\star}
\right\|_F^2 ,
\label{eq:pose_loss}
\end{equation}
where $\|\cdot\|_F$ denotes the Frobenius norm and the factor $9$
accounts for the nine elements of a rotation matrix.

\noindent\textbf{Global orientation loss.}
Let $G_{vt}\in\mathrm{SO}(3)$ denote the global hand orientation at
frame $t$ in viewpoint $v$. After transforming the ground-truth
orientation into the corresponding camera coordinate system, we apply
the same rotation-matrix loss:
\begin{equation}
\mathcal{L}_{\mathrm{orient}}
=
\frac{1}{9NT}
\sum_{v=1}^{N}\sum_{t=1}^{T}
\left\|
\widehat{G}_{vt}-G_{vt}^{\star}
\right\|_F^2
\label{eq:orient_loss}
\end{equation}

\noindent\textbf{Shape loss.}
We supervise the MANO shape parameters
$\widehat{\boldsymbol{\beta}}\in\mathbb{R}^{10}$ using a Euclidean loss:
\begin{equation}
\mathcal{L}_{\mathrm{shape}}
=
\left\|
\widehat{\boldsymbol{\beta}}
-\boldsymbol{\beta}^{\star}
\right\|_2
\label{eq:shape_loss}
\end{equation}

\noindent\textbf{3D joint loss.}
We further supervise the 3D hand geometry. Let
$\widehat{\mathbf{J}}^{0}_{vtj}$ and
$\mathbf{J}^{0,\star}_{vtj}$ denote the MANO joint locations generated
from the predicted and ground-truth parameters, respectively, where the
global orientation in the corresponding camera coordinate system is
retained while the global translation is set to zero. We compute the
average Euclidean distance over all $J=16$ native MANO joints, including
the wrist:
\begin{equation}
\mathcal{L}_{\mathrm{joint}}
=
\frac{1}{NTJ}
\sum_{v=1}^{N}\sum_{t=1}^{T}\sum_{j=1}^{J}
\left\|
\widehat{\mathbf{J}}^{0}_{vtj}
-\mathbf{J}^{0,\star}_{vtj}
\right\|_2
\label{eq:joint_loss}
\end{equation}
This loss is independent of the predicted global translation.

\subsubsection{Image-Space Localization Supervision}

To improve hand localization and exploit visual evidence from different
hand regions, we select the wrist and five metacarpophalangeal joints as
six sparse localization anchors. For each viewpoint and frame, the model
predicts the image coordinates and depth of these anchors. Their recovered
3D locations are subsequently used to estimate the global hand translation.

Let $\mathcal{S}$ denote the anchor set, with $|\mathcal{S}|=6$.
We first project camera-space 3D joints onto the image plane using the
camera intrinsic matrix $K_v$. The horizontal and vertical coordinates
are normalized by the image width $W=640$ and height $H=480$,
respectively, followed by subtracting $0.5$. The resulting normalized
image domain is therefore $[-0.5,0.5]^2$, with the image center at
$(0,0)$. We denote this projection and normalization operation by
$\overline{\pi}_v$.

\noindent\textbf{2D joint anchor loss.}
Let
$\widehat{\mathbf{u}}_{vta}\in\mathbb{R}^{2}$
denote the predicted normalized image coordinate of anchor $a$.
Its ground-truth target is obtained by projecting the corresponding
camera-space 3D joint:
\begin{equation}
\mathbf{u}_{vta}^{\star}
=
\overline{\pi}_v
\left(
\mathbf{J}_{vta}^{\star}
\right)
\label{eq:uv_target}
\end{equation}
We supervise the anchor locations using
\begin{equation}
\mathcal{L}_{\mathrm{uv}}
=
\frac{1}{6NT}
\sum_{v=1}^{N}\sum_{t=1}^{T}
\sum_{a\in\mathcal{S}}
\left\|
\widehat{\mathbf{u}}_{vta}
-\mathbf{u}_{vta}^{\star}
\right\|_2
\label{eq:uv_loss}
\end{equation}

\noindent\textbf{Depth loss.}
The localization branch additionally predicts a focal-normalized
log-depth for each anchor. Let $z_{vta}^{\star}$ denote its ground-truth
depth in camera coordinates, and let $f_{x,v}$ and $f_{y,v}$ denote the
horizontal and vertical focal lengths. The depth target is defined as
\begin{equation}
d_{vta}^{\star}
=
\log\left(
\frac{z_{vta}^{\star}}{f_v}
\right)
\qquad
f_v =
\sqrt{
\frac{f_{x,v}f_{y,v}}{WH}
}
\label{eq:depth_target}
\end{equation}
We supervise the predicted depth $\widehat{d}_{vta}$ using the Smooth
L1 loss:
\begin{equation}
\mathcal{L}_{\mathrm{depth}}
=
\frac{1}{6NT}
\sum_{v=1}^{N}\sum_{t=1}^{T}
\sum_{a\in\mathcal{S}}
\rho
\left(
\widehat{d}_{vta}-d_{vta}^{\star}
\right)
\label{eq:depth_loss}
\end{equation}
where
\begin{equation}
\rho(e)=
\begin{cases}
\frac{1}{2}e^2, & |e|<1,\\
|e|-\frac{1}{2}, & |e|\geq 1.
\end{cases}
\end{equation}

\noindent\textbf{Anchor-based localization.}
To recover the global translation, we first back-project the predicted
image coordinates and depths of the six anchors into camera space,
yielding $\widehat{\mathbf{Q}}_{vta}$. We then average the offsets between
the recovered anchor positions and the corresponding zero-translation
MANO joints:
\begin{equation}
\widehat{\mathbf{t}}_{vt}
=
\frac{1}{6}
\sum_{a\in\mathcal{S}}
\left(
\widehat{\mathbf{Q}}_{vta}
-\widehat{\mathbf{J}}^{0}_{vta}
\right)
\label{eq:translation_recovery}
\end{equation}
During back-projection, we recover metric depth using
$f_v\exp(\operatorname{clip}(\widehat{d}_{vta},-3,2))$ for numerical
stability. The depth loss in Eq.~\ref{eq:depth_loss}, however, is applied
to the unclipped prediction.

\noindent\textbf{2D projection loss.}
We additionally constrain the projection of the reconstructed 3D hand.
Let
\begin{equation}
\widehat{\mathbf{J}}_{vtj}
=
\widehat{\mathbf{J}}^{0}_{vtj}
+\widehat{\mathbf{t}}_{vt}
\end{equation}
denote the predicted camera-space joint after applying the recovered
translation, and let $\mathbf{J}^{\star}_{vtj}$ denote its ground-truth
counterpart. We minimize the average image-space projection error:
\begin{equation}
\mathcal{L}_{\mathrm{proj}}
=
\frac{1}{NTJ}
\sum_{v=1}^{N}\sum_{t=1}^{T}\sum_{j=1}^{J}
\left\|
\overline{\pi}_v
\left(
\widehat{\mathbf{J}}_{vtj}
\right)
-
\overline{\pi}_v
\left(
\mathbf{J}^{\star}_{vtj}
\right)
\right\|_2 .
\label{eq:proj_loss}
\end{equation}

\subsubsection{Hand Detection Supervision}

\noindent\textbf{Hand detection loss.}
The confidence branch predicts whether the left or right hand is present
in the input video. Let $p_s=\sigma(c_s)$ denote the predicted probability
for hand side
$s\in\{\mathrm{left},\mathrm{right}\}$, and let
$h_s\in\{0,1\}$ indicate whether the corresponding hand has a valid MANO
annotation. We use the binary cross-entropy loss averaged over the two hand
sides:
\begin{equation}
\mathcal{L}_{\mathrm{conf}}
=
-\frac{1}{2}
\sum_{s\in\{\mathrm{left},\mathrm{right}\}}
\left[
h_s\log p_s
+
(1-h_s)\log(1-p_s)
\right].
\label{eq:conf_loss}
\end{equation}
This term provides video-level supervision for hand detection.

\subsubsection{Loss Weights}

We use the following loss weights in all experiments:
\begin{equation}
\begin{aligned}
\lambda_{\mathrm{pose}} &= 1,
&\lambda_{\mathrm{orient}} &= 0.1, \\
\lambda_{\mathrm{shape}} &= 0.05,
&\lambda_{\mathrm{joint}} &= 5, \\
\lambda_{\mathrm{proj}} &= 1,
&\lambda_{\mathrm{uv}} &= 1, \\
\lambda_{\mathrm{depth}} &= 0.1,
&\lambda_{\mathrm{conf}} &= 1.
\end{aligned}
\label{eq:loss_weights}
\end{equation}

\subsection{Implementation Details}
\label{supp:implementation details}

We train the multi-view video generation model for three days in Stage I. In Stage II, we adopt a progressive training schedule to improve computational efficiency under the available GPU memory budget. The first phase uses only the input view, with all View Attention modules disabled, to learn hand pose estimation from monocular features. The second phase enables all View Attention modules to incorporate complementary information across multiple views. The two phases last two and three days, respectively. All training is conducted on eight NVIDIA A100 80 GB GPUs with a learning rate of $1\times 10^{-4}$.

During training, we sample at most four novel viewpoints, ensuring that the angular difference between each sampled viewpoint and the input viewpoint does not exceed 85\textdegree. The angular constraint is intended to introduce useful viewpoint variation without requiring excessive extrapolation into regions unobserved in the input.

\subsection{HOIGen-1M Data Processing}
\label{supp:hoigen_processing}

We describe the data processing pipeline used to construct
degraded-to-clean video pairs from Internet hand-object interaction (HOI)
videos. As illustrated in Figure~\ref{fig:hoigen_pipeline}, the pipeline
consists of two stages. We first apply transition, camera-motion, and
geometric-confidence filtering to identify video clips suitable for
geometric reconstruction. We then reconstruct frame-wise 3D point clouds
and synthesize degraded videos by sampling novel viewpoints and simulating
view-dependent occlusions. The resulting degraded sequences are paired with
the original RGB videos for training.

\subsubsection{Data Filtering and Preprocessing}

\noindent\textbf{Data source and filtering strategy.}
We use HOIGen-1M~\citep{HOIGen} as the source of scalable monocular HOI
videos. The dataset covers diverse object categories, interaction motions,
and capture conditions. For our geometric processing, we retain clips with
temporally continuous content, sufficiently reliable geometry, and limited
camera motion.

To reduce the computational cost of subsequent reconstruction and synthetic
degradation, we adopt a conservative cascading filtering strategy. Videos are
sequentially processed by transition detection, static-camera filtering,
preliminary quality checks, and geometric-confidence filtering. Only clips
with sufficient evidence of satisfying the quality criteria are passed to the
next stage; ambiguous or inconsistent samples are discarded. This strategy
prioritizes geometric reliability at the cost of a lower data retention rate.

\noindent\textbf{Transition filtering.}
We detect shot boundaries and gradual transitions by measuring color and
structural differences between adjacent frames together with short-term
brightness variations. Only temporally continuous clips are retained,
preventing content from different shots from being mixed during geometric
reconstruction and temporal modeling.

\noindent\textbf{Static-camera filtering.}
We use optical-flow-based motion analysis to identify clips with approximately
static backgrounds. This filtering step suppresses videos with substantial
camera motion so that the observed changes are dominated by human and object
motion.

\noindent\textbf{Quality and geometric-confidence filtering.}
We first remove videos with undesirable visual properties, such as black
borders, portrait layouts, or abnormal content changes. We then reconstruct
the candidate clips using VGGT-$\Omega$ and evaluate their geometric
reliability using the confidence predicted for each reconstructed point.
Clips with consistently low geometric confidence are discarded to reduce the
influence of unreliable geometry on subsequent degradation generation.

\noindent\textbf{Clip standardization.}
The retained videos are divided into fixed-length clips and resized to a
consistent spatial resolution. Each sample contains $T=49$ frames at
$640\times480$ resolution, providing frame-wise correspondence between the
original and degraded videos used during training.

\subsubsection{Synthetic Degraded-to-Clean Pair Construction}

Given a retained monocular video, we synthesize incomplete observations that
mimic the artifacts encountered during cross-view warping. Specifically, we
sample virtual novel viewpoints, determine the scene points visible from each
viewpoint, and warp these visible points back to the original camera. This
procedure introduces structured missing regions caused by occlusion and
viewpoint changes while preserving temporal and spatial alignment with the
original RGB sequence.

\noindent\textbf{Frame-wise geometry reconstruction.}
For a standardized RGB sequence
$\mathcal{I}=\{I_t\}_{t=1}^{T}$ with $T=49$, we process the entire sequence
using VGGT-$\Omega$ to obtain the per-frame depth $D_t$, confidence map
$S_t$, camera intrinsics $K_t$, and world-to-camera extrinsics
$[R_t\mid\mathbf{t}_t]$.

\noindent\textbf{Reliable dynamic point-cloud construction.}
Before back-projection, we remove low-confidence points, invalid depths, and
unstable points near depth discontinuities. Let $\mathcal{N}(\mathbf{u})$
denote the $3\times3$ neighborhood of pixel $\mathbf{u}$. We define the local
relative depth variation as
\begin{equation}
e_t(\mathbf{u})
=
\frac{
\max_{\mathbf{v}\in\mathcal{N}(\mathbf{u})}D_t(\mathbf{v})
-
\min_{\mathbf{v}\in\mathcal{N}(\mathbf{u})}D_t(\mathbf{v})
}{
\max\left(|D_t(\mathbf{u})|,10^{-6}\right)
}.
\label{eq:local_depth_variation}
\end{equation}
We retain a pixel only when its depth and confidence are finite, its depth is
positive, $S_t(\mathbf{u})>\tau_{\mathrm{point}}$, and
$e_t(\mathbf{u})\leq0.03$. The last criterion removes floating points that
frequently occur around depth discontinuities. The remaining pixels are
back-projected to construct a dynamic point cloud $\mathcal{P}_t$ for each
frame.

\noindent\textbf{Scene-center estimation and novel-view sampling.}
We estimate a reference depth from the reconstructed point clouds using the
$33$rd percentile of the valid point depths and place a reference center
$\mathbf{s}$ at the corresponding position along the optical axis of the
source camera.

We then sample virtual cameras on a sphere centered at $\mathbf{s}$, with all
sampled cameras oriented toward the reference center. We sample $12$ novel
viewpoints for each clip. To introduce diverse occlusion patterns while
avoiding excessively large viewpoint changes, the sampling region is
restricted to the lateral and upper directions relative to the source
camera. Let $\alpha$ and $\beta$ denote the yaw and upward pitch offsets,
respectively. We constrain the sampling range using an upper-half ellipse:
\begin{equation}
\frac{\alpha^2}{\alpha_{\max}^2}
+
\frac{\beta^2}{\beta_{\max}^2}
\leq 1,
\qquad
0\leq\beta\leq\beta_{\max},
\label{eq:view_sampling}
\end{equation}
where $\alpha_{\max}$ and $\beta_{\max}$ denote the maximum yaw and pitch
offsets. This coupled constraint prevents both directions from simultaneously
taking extreme values.

Each virtual camera inherits the intrinsics of the fixed source camera, while
its orientation is adjusted such that its optical axis passes through
$\mathbf{s}$. The cameras remain fixed throughout each video clip.

\noindent\textbf{Novel-view visibility filtering and source-view reprojection.}
For each frame, we first project $\mathcal{P}_t$ into a sampled virtual
camera and retain only points lying inside its field of view. We then apply a
depth-based visibility test to remove points occluded by closer surfaces along
similar viewing directions. The retained points therefore approximate the
portion of the reconstructed scene visible from the sampled novel viewpoint.

These visible points are subsequently projected back to the source camera to
produce a degraded frame $\widetilde{I}_t^{(v)}$. Pixels not covered by any
projected point are filled with black. This procedure mimics the structured
missing regions caused by occlusion and field-of-view differences when
observations from a novel viewpoint are warped back to the source view.
Applying the procedure to all frames produces a degraded sequence that is
temporally aligned with the original RGB video.

The synthesized degraded video and its corresponding original RGB sequence
form a degraded-to-clean training pair. During training, the latent
representation of the degraded video is used as the conditioning input,
while the latent representation of the original video serves as the clean
reconstruction target. Since HOIGen-1M contains diverse scenes, objects,
interaction motions, and capture conditions, and our novel-view sampling
further introduces varying occlusion patterns, the resulting training pairs
provide substantially broader visual and geometric diversity than controlled
multi-view HOI datasets. This enables the model to learn recovery from
incomplete warp conditions across diverse HOI content rather than relying on
specific scenes, objects, or interaction patterns.

\subsection{Evaluation Metrics}
\label{app:evaluation_metrics}

Following ViDiHand~\citep{wang2026surprising}, we evaluate hand reconstruction
from two aspects: hand detection and pose reconstruction, using nine metrics
in total. All 3D quantities are evaluated in the camera coordinate system.
We use $\widehat{\cdot}$ and $(\cdot)^\star$ to denote predicted and
ground-truth quantities, respectively.

\subsubsection{Hand Detection}

\noindent\textbf{Evaluation targets and matching.}
A ground-truth hand is considered to be inside the image if at least one of
its joints has depth $z>0.01\,\mathrm{m}$ and projects inside the image region
$[0,W)\times[0,H)$. This criterion only determines whether the hand lies
inside the camera field of view and does not exclude joints occluded by
objects.

We retain predictions with hand confidence greater than $0.5$.
Predicted and ground-truth hands are matched using the 2D bounding boxes
obtained by projecting their MANO meshes onto the image plane.
For ground-truth hands, we enlarge the bounding-box width and height by a
factor of $1.1$ around the box center. Candidate matches are required to
have the same hand side and an IoU greater than $0.1$.
We then perform one-to-one greedy matching in descending order of IoU.
Matched pairs are counted as true positives (TP), unmatched ground-truth
hands as false negatives (FN), and unmatched valid predictions as false
positives (FP). Let $n_{\mathrm{TP}}$, $n_{\mathrm{FN}}$, and
$n_{\mathrm{FP}}$ denote their counts over the entire test set.

\noindent\textbf{Frame accuracy (FAcc).}
FAcc measures the fraction of frames containing neither missed detections nor
false positives. A frame is counted as correct only when all in-frame
ground-truth hands are detected and no extra valid prediction is produced.

\noindent\textbf{F$_1$ score.}
We report the F$_1$ score to jointly account for false positives and false
negatives:
\begin{equation}
\mathrm{F}_1
=
\frac{2n_{\mathrm{TP}}}
{2n_{\mathrm{TP}}+n_{\mathrm{FN}}+n_{\mathrm{FP}}}.
\label{eq:f1_metric}
\end{equation}

\subsubsection{Pose Reconstruction}

For a single hand, let $\widehat{\mathbf{J}}_j$ and
$\mathbf{J}_j^\star$ denote the predicted and ground-truth joint positions,
and let $\widehat{\mathbf{V}}_v$ and $\mathbf{V}_v^\star$ denote the
corresponding MANO mesh vertices. We evaluate $J=21$ joints and $V=778$
vertices. Joint $j=1$ denotes the wrist.

\noindent\textbf{MPJPE and PA-MPJPE.}
For MPJPE, the predicted and ground-truth joints are independently aligned
to their corresponding wrist locations before computing the mean Euclidean
distance:
\begin{equation}
e_{\mathrm{MPJPE}}
=
\frac{1}{J}
\sum_{j=1}^{J}
\left\|
(\widehat{\mathbf{J}}_j-\widehat{\mathbf{J}}_1)
-
(\mathbf{J}_j^\star-\mathbf{J}_1^\star)
\right\|_2 .
\label{eq:mpjpe}
\end{equation}
Wrist alignment removes the effect of global translation while retaining
differences in global orientation, scale, and hand articulation.

PA-MPJPE is computed after Procrustes alignment. Let
$\widehat{\mathbf{J}}_j^{\mathrm{PA}}$ denote the aligned predicted joint:
\begin{equation}
e_{\mathrm{PA\text{-}MPJPE}}
=
\frac{1}{J}
\sum_{j=1}^{J}
\left\|
\widehat{\mathbf{J}}_j^{\mathrm{PA}}
-
\mathbf{J}_j^\star
\right\|_2 .
\label{eq:pa_mpjpe}
\end{equation}
The alignment permits a proper rotation but excludes reflections.
Both MPJPE and PA-MPJPE are reported in millimeters.

\noindent\textbf{MPVPE and PA-MPVPE.}
MPVPE and PA-MPVPE are defined analogously to MPJPE and PA-MPJPE,
respectively, with the 21 hand joints replaced by the $778$ corresponding
MANO mesh vertices. These metrics measure the reconstruction error of the
full hand surface and are reported in millimeters.

\noindent\textbf{End-point error (EPE).}
EPE measures the image-space distance between corresponding projected joints.
Let $\pi$ denote perspective projection using the camera intrinsics.
For joint $j$, we define
\begin{equation}
e_{\mathrm{EPE},j}
=
\min\left(
\left\|
\pi(\widehat{\mathbf{J}}_j)
-
\pi(\mathbf{J}_j^\star)
\right\|_2,
\sqrt{W^2+H^2}
\right).
\label{eq:epe}
\end{equation}
We evaluate only ground-truth joints with depth greater than
$0.01\,\mathrm{m}$ whose projections lie inside the image.
The final EPE is averaged over all such joints and reported in pixels.

\noindent\textbf{Global orientation error (GO).}
GO measures the geodesic angular difference between the predicted and
ground-truth MANO global rotations. Let
$\widehat{G},G^\star\in\mathrm{SO}(3)$ denote the corresponding rotation
matrices in the camera coordinate system. We compute
\begin{equation}
e_{\mathrm{GO}}
=
\arccos\left(
\frac{
\operatorname{tr}(\widehat{G}^{\top}G^\star)-1
}{2}
\right).
\label{eq:go}
\end{equation}
The error is reported in degrees and lies in $[0,180]$.

\noindent\textbf{Camera-space translation error (CT).}
CT measures the Euclidean distance between the predicted and ground-truth
MANO global translations:
\begin{equation}
e_{\mathrm{CT}}
=
\left\|
\widehat{\mathbf{t}}
-
\mathbf{t}^\star
\right\|_2 .
\label{eq:ct}
\end{equation}
Both translations follow the same camera-coordinate convention.
CT is reported in meters and measures the error of the global hand position,
including depth. We use the MANO translation parameter rather than the
decoded wrist-joint location.

\subsubsection{Presence-Aware Pose Evaluation}
\label{app:presence_aware_metrics}

Evaluating pose errors only on successfully detected hands excludes missed
detections from the statistics. Since challenging cases, such as severe
occlusion or complex hand-object interactions, are more likely to be missed,
such an evaluation may bias the results toward easier examples and
overestimate reconstruction performance. Following ViDiHand~\citep{wang2026surprising},
we therefore include every in-frame ground-truth hand in pose evaluation.

We use the suffix ``-p'' to denote presence-aware pose metrics, where
$p$ stands for \emph{presence}. For a successfully matched prediction, the
corresponding error is computed using the definitions above. For a missed
ground-truth hand, we assign an error according to the following rules.

\noindent\textbf{MPJPE-p and PA-MPJPE-p.}
For a missed hand, we construct a MANO hand of the same side using the mean
shape and mean local pose, with identity global rotation and zero translation.
We wrist-align this canonical hand and the ground-truth hand and compute the
MPJPE. The resulting error is used for both MPJPE-p and PA-MPJPE-p.
We do not apply Procrustes alignment for missed detections, preventing
rotation and scale alignment from artificially reducing the miss penalty.

\noindent\textbf{MPVPE-p and PA-MPVPE-p.}
We use the vertices of the same canonical MANO hand and compute MPVPE after
wrist alignment with the ground-truth mesh. The resulting value is used for
both MPVPE-p and PA-MPVPE-p, again without Procrustes alignment.

\noindent\textbf{EPE-p.}
For a missed hand, each in-frame ground-truth joint is assigned the image
diagonal $\sqrt{W^2+H^2}$ as its pixel error.

\noindent\textbf{GO-p.}
For a missed hand, we set the predicted global rotation to the identity,
$\widehat{G}=I_3$, and compute the angular error to the ground-truth
orientation using Eq.~\ref{eq:go}.

\noindent\textbf{CT-p.}
For a missed hand, we set the predicted translation to zero,
$\widehat{\mathbf{t}}=\mathbf{0}$. Its contribution is therefore
\begin{equation}
e_{\mathrm{CT\text{-}p}}
=
\left\|
\mathbf{t}^\star
\right\|_2 .
\end{equation}

The resulting presence-aware metrics jointly reflect detection coverage and
reconstruction accuracy, preventing methods that miss difficult samples from
being favored solely because pose errors are computed only on successfully
detected hands.

\subsection{Inference Cost}
\label{supp:inference_cost}

We evaluate the computational efficiency of HandCrafter in terms of inference throughput (frames per second, FPS) and peak GPU memory consumption, and compare it against existing baselines in Table~\ref{tab:inference_cost}. We divide the inference procedure of HandCrafter into two stages: \emph{Preprocessing} and \emph{Main Backbone}. Specifically, the \emph{Preprocessing} stage includes geometric reconstruction with VGGT-$\Omega$, point cloud back-projection and cross-view warping, and video latent encoding via the VAE encoder. During this stage, both VGGT-$\Omega$ and the VAE encoder are kept resident on the GPU simultaneously without any CPU offloading. The \emph{Main Backbone} stage then takes the encoded VAE latents as input and performs multi-view representation extraction and structured decoding to output the final MANO parameters. Since the computational overhead of HandCrafter varies with the number of novel viewpoints, we report the inference cost for $V \in \{1, 2, 3\}$ novel views. For all competing baselines, we report their end-to-end inference speed and peak GPU memory usage.

\begin{table*}[htbp]
    \centering
    \caption{\textbf{Inference speed and GPU memory comparison.} We report inference cost of HandCrafter across different numbers of novel views ($V \in \{1, 2, 3\}$) compared with other baseline methods.}
    \label{tab:inference_cost}
    \setlength{\tabcolsep}{5pt}
    \renewcommand{\arraystretch}{1.15}
    \resizebox{\textwidth}{!}{
        \begin{tabular}{l*{11}{c}}
            \toprule
            & \multicolumn{6}{c}{\textbf{HandCrafter (Ours)}}
            & & & & & \\
            \cmidrule(lr){2-7}
            & \multicolumn{3}{c}{\emph{Preprocessing}}
            & \multicolumn{3}{c}{\emph{Main Backbone}}
            & \textbf{WiLoR}
            & \textbf{HaMeR}
            & \textbf{HaWoR}
            & \textbf{HaPTIC}
            & \textbf{OmniHands} \\
            \cmidrule(lr){2-4} \cmidrule(lr){5-7}
            & $V=1$ & $V=2$ & $V=3$
            & $V=1$ & $V=2$ & $V=3$
            & & & & & \\
            \midrule
            FPS $\uparrow$
            & 8.98 & 7.62 & 6.61
            & 27.81 & 17.88 & 12.90
            & 8.47 & 1.51 & 1.89 & 1.36 & 1.50 \\
            GPU Memory (GB) $\downarrow$
            & 13.23 & 13.26 & 13.30
            & 8.73 & 9.60 & 10.47
            & 4.27 & 11.60 & 12.23 & 11.71 & 12.01 \\
            \bottomrule
        \end{tabular}
    }
\end{table*}

\subsection{Occlusion Stratification}
\label{supp:occlusion}

We construct occlusion subsets of ARCTIC using geometry-based visibility rules, considering only hand occlusions caused by the manipulated object or the other hand. For each of the 49 sampled frames in a clip, we reconstruct the MANO hand meshes and object mesh from the dataset annotations and render their depth maps separately using the camera parameters. We define each hand's occlusion ratio as the number of occluded pixels divided by its projected area when rendered in isolation; a pixel is considered occluded only if the occluding surface is more than 1 mm closer to the camera than the hand surface. We classify clips according to the following rules:

\begin{itemize}
    \item \textbf{Severe.} At least one hand has an occlusion ratio of at least 90\% in at least 50\% of the sampled frames. The occluded hand may alternate between the left and right hands across frames.

    \item \textbf{Moderate.} The clip does not qualify as severe, and the same hand has an occlusion ratio of at least 50\% in at least 50\% of the sampled frames.

    \item \textbf{Light.} Each hand's mean occlusion ratio is at most 10\%; both hands have occlusion ratios of at most 20\% in at least 90\% of the sampled frames; and neither hand exceeds 30\% occlusion in any sampled frame.
\end{itemize}

Clips that satisfy none of these criteria are excluded, yielding three mutually exclusive occlusion subsets.

\raggedbottom
\subsection{Analysis of Video Reconstruction Quality}
\label{supp:video_reconstruction_quality}

\begin{figure}[!tb]
    \centering
    \includegraphics[width=\linewidth]{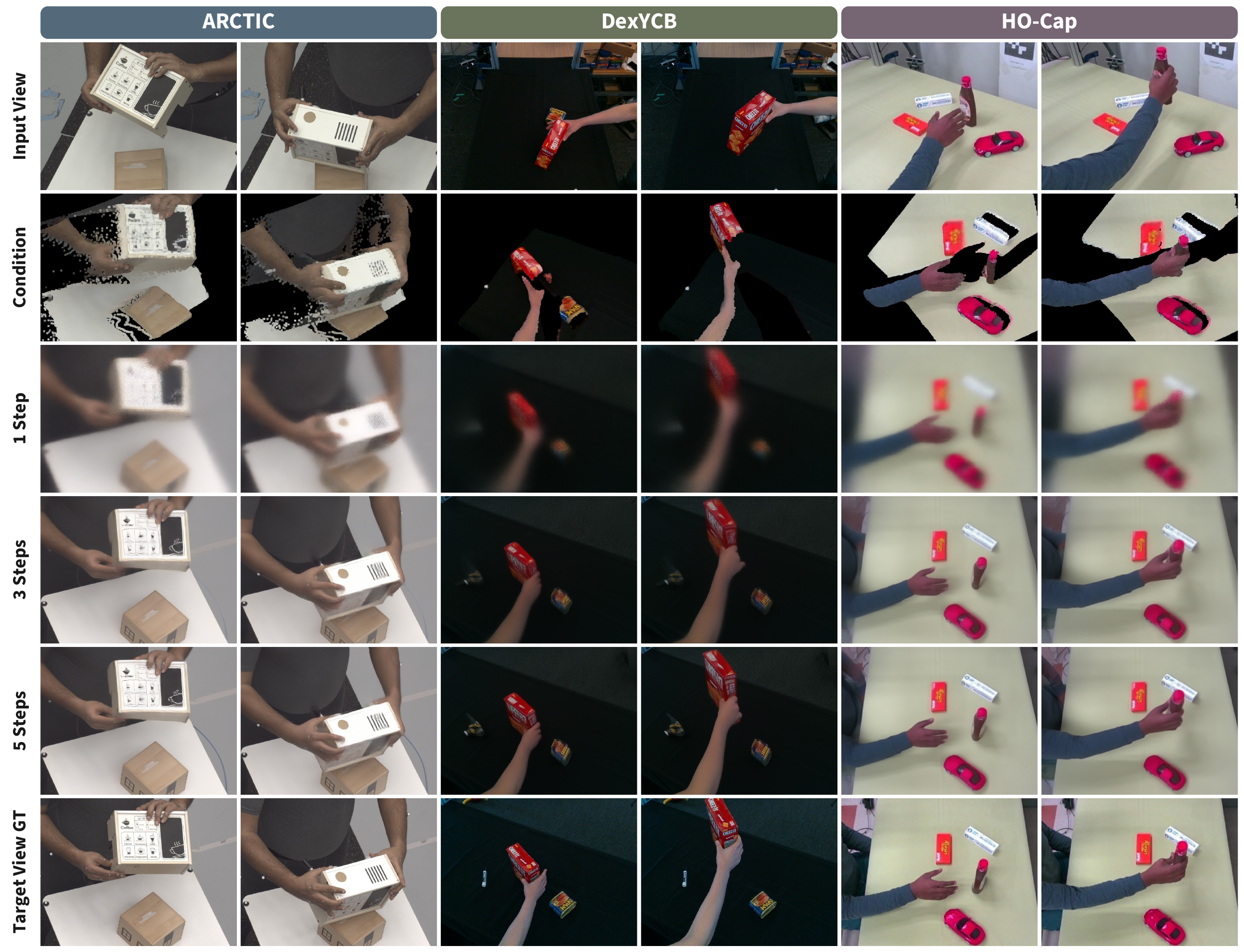}
    \caption{\textbf{Qualitative comparison of novel-view video generation across different denoising steps.} From top to bottom, we visualize the input views, warped target-view conditions, novel-view frames synthesized with 1, 3, and 5 denoising steps, and target-view ground truth across ARCTIC, DexYCB, and HO-Cap dataset. The visual quality of the generated frames consistently improves as more denoising steps are applied. Within fewer denoising steps, the model first establishes the coarse contours of the scene, whereas additional denoising steps progressively refine and complete background details.}
    \label{fig:video_quality}
\end{figure}

We evaluate the quality of the generated novel-view videos and its relationship with 3D hand pose estimation performance across different denoising steps on a subset of the ARCTIC test set in Table~\ref{tab:video_reconstruction_quality}.

To assess video generation quality, we report four metrics: PSNR, SSIM, LPIPS, and Hand-crop LPIPS, where Hand-crop LPIPS is computed by cropping the bounding box around the ground-truth hand location and evaluating LPIPS within the cropped region. As the number of denoising steps increases, the quality of the generated videos steadily improves (Figure~\ref{fig:video_quality}), as reflected by the consistent decrease in both LPIPS and Hand-crop LPIPS. Note that PSNR and SSIM do not reflect this upward trend because pixel-level similarity metrics inherently favor blurry, over-smoothed images that average out high-frequency uncertainty, whereas sharper details synthesized at larger denoising steps may incur slight pixel-wise misalignments with the ground truth.

Meanwhile, increasing the number of denoising steps brings only minor changes to the 3D hand pose estimation metrics, indicating that the multi-view latent representations from a single denoising step already provide sufficient spatial cues for hand reconstruction. Therefore, all hand pose evaluations in this paper are conducted within a single forward pass (i.e., one denoising step), which allows our model to achieve the favorable inference cost reported in Sec.~\ref{supp:inference_cost}.

\begin{figure}[!tb]
    \centering
    \includegraphics[width=1\linewidth]{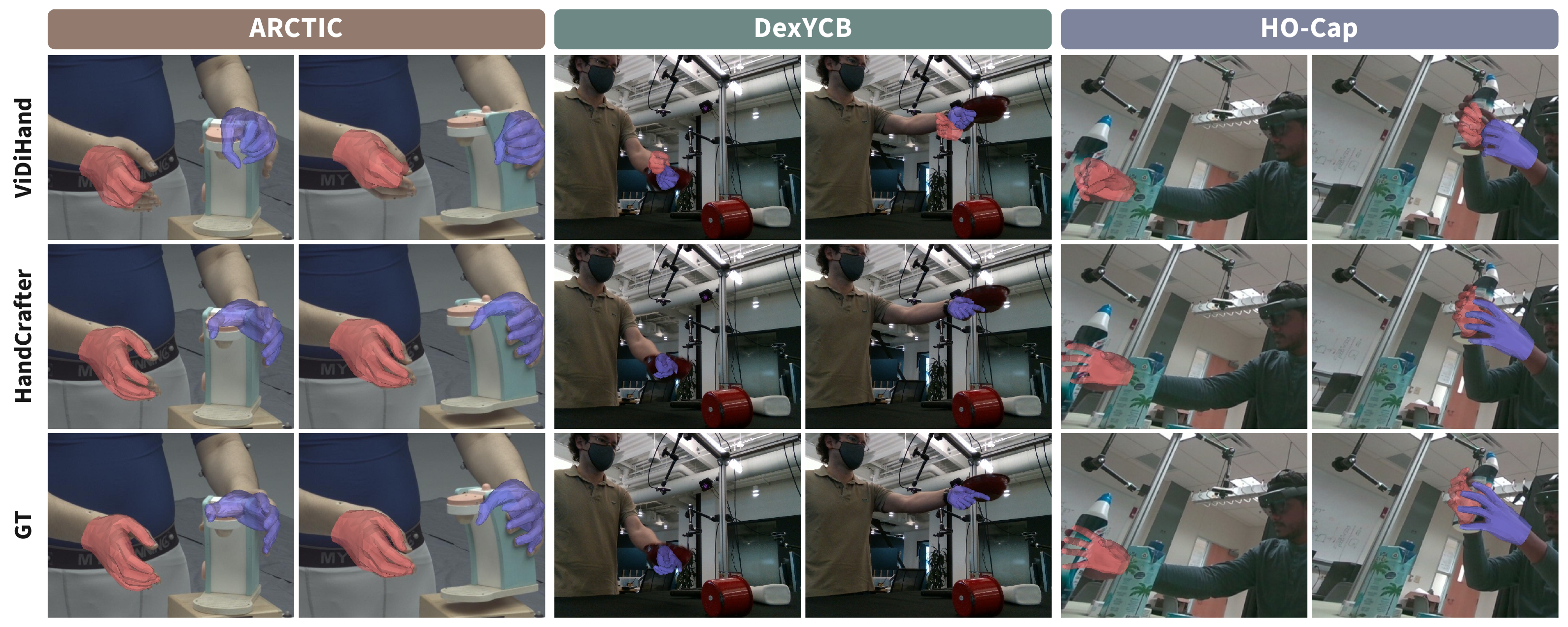}
    \caption{\textbf{Qualitative comparison with ViDiHand~\citep{wang2026surprising}.} Under challenging hand-object interactions and occlusions, HandCrafter avoids the missed or false detections and pose misalignments exhibited by ViDiHand, producing more accurate and plausible 3D hand meshes.}
    \label{fig:vidihand_comparison}
\end{figure}

\begin{table*}[!htbp]
    \centering
    \caption{\textbf{Quantitative evaluation of video generation and hand reconstruction across different denoising steps.}}
    \label{tab:video_reconstruction_quality}
    \setlength{\tabcolsep}{5pt}
    \renewcommand{\arraystretch}{1.15}
    \resizebox{\textwidth}{!}{
        \begin{tabular}{c*{8}{c}}
            \toprule
            \multirow[c]{2}{*}[-1.6ex]{\makecell[c]{\textbf{Denoising}\\\textbf{Steps}}}
            & \multicolumn{4}{c}{\textbf{Video Reconstruction Quality}}
            & \multicolumn{4}{c}{\textbf{Hand Reconstruction Quality}} \\
            \cmidrule(lr){2-5} \cmidrule(lr){6-9}
            & PSNR $\uparrow$
            & SSIM $\uparrow$
            & LPIPS $\downarrow$
            & \makecell[c]{Hand-crop\\LPIPS $\downarrow$}
            & \makecell[c]{MPJPE-p $\downarrow$\\(mm)}
            & \makecell[c]{MPVPE-p $\downarrow$\\(mm)}
            & \makecell[c]{EPE-p $\downarrow$\\(px)}
            & \makecell[c]{CT-p $\downarrow$\\(m)} \\
            \midrule
            1 & 21.06 & 0.764 & 0.595 & 0.592 & 13.70 & 13.29 & 16.85 & 0.154 \\
            3 & 20.51 & 0.754 & 0.394 & 0.465 & 13.15 & 12.77 & 16.12 & 0.134 \\
            5 & 20.10 & 0.743 & 0.357 & 0.428 & 13.30 & 12.91 & 16.36 & 0.141 \\
            \bottomrule
        \end{tabular}
    }
\end{table*}

\subsection{Comparison with ViDiHand}
\label{supp:vidihand_comparison}

ViDiHand~\citep{wang2026surprising} is a recent method that leverages a pretrained monocular video diffusion model for 3D hand motion reconstruction. However, the original ViDiHand model is primarily trained on egocentric data. For a fair comparison, we train ViDiHand using the exact same training data as HandCrafter on eight NVIDIA A100 80 GB GPUs for three days.

As shown in Table~\ref{tab:vidihand_comparison}, HandCrafter outperforms ViDiHand overall across ARCTIC, DexYCB, and the unseen HO-Cap benchmark. Qualitative comparisons in Figure~\ref{fig:vidihand_comparison} further show that under challenging hand-object occlusions, HandCrafter reconstructs more accurate 3D hand poses that closely align with the ground truth. Notably, while both methods build upon pretrained video diffusion backbones and are trained on identical data, ViDiHand infers hand motion solely from monocular representations of the observed sequence, whereas HandCrafter synthesizes complementary viewpoints to aggregate cross-view diffusion features. This consistent overall advantage demonstrates the value of multi-view generative priors in resolving spatial ambiguities and occlusions for 3D hand pose estimation.

\begin{figure}[!tb]
    \centering
    \includegraphics[width=1\linewidth]{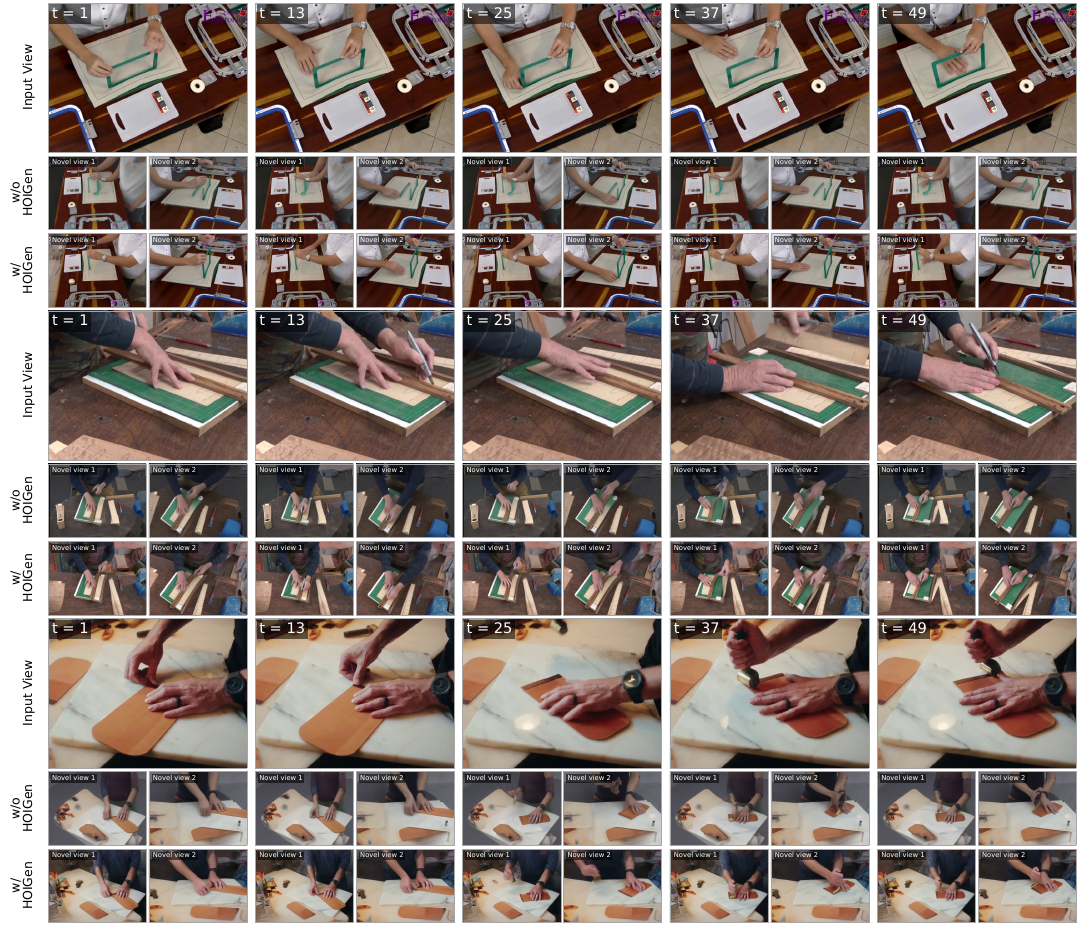}
    \caption{\textbf{Effect of HOIGen-1M training data on in-the-wild novel-view synthesis.}}
    \label{fig:hoigen_ablation}
\end{figure}

\begin{table*}[!htbp]
    \centering
    \caption{\textbf{Quantitative comparison with ViDiHand~\citep{wang2026surprising}.}}
    \label{tab:vidihand_comparison}
    \setlength{\tabcolsep}{4pt}
    \renewcommand{\arraystretch}{1.1}
    \resizebox{\textwidth}{!}{%
        \begin{tabular}{@{}l@{\hspace{7pt}}*{9}{c}@{}}
            \toprule
            \multirow{2}{*}{\textbf{Method}}
            & \multicolumn{2}{c}{\textbf{Detection}}
            & \multicolumn{4}{c}{\textbf{Pose Reconstruction}}
            & \multicolumn{3}{c}{\textbf{Localization}} \\
            \cmidrule(lr){2-3}
            \cmidrule(lr){4-7}
            \cmidrule(lr){8-10}
            & FAcc $\uparrow$
            & F1 $\uparrow$
            & \makecell[c]{MPJPE-p $\downarrow$\\(mm)}
            & \makecell[c]{PA-MPJPE-p $\downarrow$\\(mm)}
            & \makecell[c]{MPVPE-p $\downarrow$\\(mm)}
            & \makecell[c]{PA-MPVPE-p $\downarrow$\\(mm)}
            & \makecell[c]{EPE-p $\downarrow$\\(px)}
            & \makecell[c]{GO-p $\downarrow$\\($^\circ$)}
            & \makecell[c]{CT-p $\downarrow$\\(m)} \\
            \midrule
            \multicolumn{10}{c}{\textit{ARCTIC Dataset}} \\
            \addlinespace[2pt]
            ViDiHand
            & 0.9920 & \textbf{0.9964}
            & 18.51 & 8.86 & 17.89 & 8.59
            & 20.49 & 13.23 & \textbf{0.0549} \\
            HandCrafter
            & \textbf{0.9949} & 0.9960
            & \textbf{14.02} & \textbf{6.57} & \textbf{13.60} & \textbf{6.38}
            & \textbf{18.16} & \textbf{11.20} & 0.1593 \\
            \midrule
            \multicolumn{10}{c}{\textit{DexYCB Dataset}} \\
            \addlinespace[2pt]
            ViDiHand
            & 0.5697 & 0.6342
            & 19.84 & 10.76 & 19.01 & 10.24
            & 26.00 & 15.26 & 0.0603 \\
            HandCrafter
            & \textbf{0.9754} & \textbf{0.9151}
            & \textbf{14.61} & \textbf{6.74} & \textbf{14.06} & \textbf{6.42}
            & \textbf{13.56} & \textbf{11.41} & \textbf{0.0430} \\
            \midrule
            \multicolumn{10}{c}{\textit{HO-Cap Dataset}} \\
            \addlinespace[2pt]
            ViDiHand
            & 0.6099 & 0.8634
            & 22.23 & \textbf{7.70} & 21.35 & \textbf{7.44}
            & 25.71 & 16.94 & 0.0666 \\
            HandCrafter
            & \textbf{0.9670} & \textbf{0.9801}
            & \textbf{21.09} & 8.27 & \textbf{20.25} & 7.97
            & \textbf{24.44} & \textbf{15.79} & \textbf{0.0652} \\
            \bottomrule
        \end{tabular}%
    }
\end{table*}

\subsection{HOIGen-1M Ablation}
\label{supp:hoigen_ablation}

To evaluate the impact of incorporating the monocular HOIGen-1M dataset on model generalization, we train models without and with HOIGen-1M, using 20\% of the training data in both settings.

First, we compare novel-view synthesis results with and without HOIGen-1M in the
training data in Figure~\ref{fig:hoigen_ablation}. All input videos are
collected from the Internet and depict hand--object interactions in
unconstrained, real-world settings. For each example, we show selected
input frames and two novel views generated by models trained without
and with HOIGen-1M. Incorporating HOIGen-1M better preserves scene
appearance and hand--object interactions across the generated views.

Second, we conduct quantitative evaluation on the unseen HO-Cap dataset. As shown in Table~\ref{tab:hoigen_dataset_ablation}, incorporating HOIGen-1M yields substantial improvements on unseen data across all evaluation metrics. Together, these results demonstrate that augmenting multi-view training with scalable monocular HOI data significantly enhances model generalization to in-the-wild scenarios.

\begin{table*}[!htbp]
    \centering
    \caption{\textbf{Effect of HOIGen-1M training data.}}
    \label{tab:hoigen_dataset_ablation}
    \setlength{\tabcolsep}{5pt}
    \renewcommand{\arraystretch}{1.15}
    \resizebox{\textwidth}{!}{%
        \begin{tabular}{l*{8}{c}}
            \toprule
            Training data
            & F1 $\uparrow$
            & \makecell[c]{MPJPE-p $\downarrow$\\(mm)}
            & \makecell[c]{PA-MPJPE-p $\downarrow$\\(mm)}
            & \makecell[c]{MPVPE-p $\downarrow$\\(mm)}
            & \makecell[c]{PA-MPVPE-p $\downarrow$\\(mm)}
            & \makecell[c]{EPE-p $\downarrow$\\(px)}
            & \makecell[c]{GO-p $\downarrow$\\($^\circ$)}
            & \makecell[c]{CT-p $\downarrow$\\(m)} \\
            \midrule
            w/o HOIGen-1M
            & 0.6389 & 39.48 & 13.85 & 38.11 & 13.28
            & 64.13 & 34.93 & 0.1319 \\
            w/ HOIGen-1M
            & \textbf{0.8066} & \textbf{38.79} & \textbf{10.96}
            & \textbf{37.32} & \textbf{10.52} & \textbf{50.13}
            & \textbf{31.57} & \textbf{0.1170} \\
            \bottomrule
        \end{tabular}%
    }
\end{table*}

\subsection{Ablation of Dual-Decoder Design}
\label{supp:dual_decoder_ablation}

To validate the effectiveness of the dual-decoder design combining the per-view decoder $\mathcal{D}_{\mathrm{pv}}$ and the aggregation decoder $\mathcal{D}_{\mathrm{agg}}$ in our MANO decoder, we compare it against a single-decoder variant (\emph{One Decoder}). Specifically, we remove the per-view decoder $\mathcal{D}_{\mathrm{pv}}$ and retain only the aggregation decoder $\mathcal{D}_{\mathrm{agg}}$, modifying $\mathcal{D}_{\mathrm{agg}}$ to predict the global orientation $\boldsymbol{o}$ and translation $\boldsymbol{t}$ solely in the camera coordinate system of the input view rather than predicting per-view orientations and translations via $\mathcal{D}_{\mathrm{pv}}$. Keeping the training losses and all other experimental settings unchanged, we train both models using 20\% of the training data and evaluate them on the ARCTIC dataset.

As shown in Table~\ref{tab:dual_decoder_ablation}, our dual-decoder design (\emph{Dual Decoder}) consistently outperforms the single-decoder baseline across all evaluation metrics. The results demonstrate the effectiveness of the proposed dual-decoder architecture. We attribute this improvement to supervising hand localization in each per-view camera coordinate system, which simultaneously reduces the learning difficulty of the model and provides denser supervision signals across viewpoints, thereby leading to superior overall performance.

\begin{table*}[!htbp]
    \centering
    \caption{\textbf{Ablation study on the dual-decoder design.}}
    \label{tab:dual_decoder_ablation}
    \setlength{\tabcolsep}{3pt}
    \renewcommand{\arraystretch}{1.15}
    \resizebox{\textwidth}{!}{%
        \begin{tabular}{l*{10}{c}}
            \toprule
            Method
            & FAcc $\uparrow$
            & Recall $\uparrow$
            & F1 $\uparrow$
            & \makecell[c]{MPJPE-p $\downarrow$\\(mm)}
            & \makecell[c]{PA-MPJPE-p $\downarrow$\\(mm)}
            & \makecell[c]{MPVPE-p $\downarrow$\\(mm)}
            & \makecell[c]{PA-MPVPE-p $\downarrow$\\(mm)}
            & \makecell[c]{EPE-p $\downarrow$\\(px)}
            & \makecell[c]{GO-p $\downarrow$\\($^\circ$)}
            & \makecell[c]{CT-p $\downarrow$\\(m)} \\
            \midrule
            \emph{One Decoder}
            & 0.8954 & 0.9492 & 0.9472
            & 44.60 & 19.26 & 43.24 & 18.67
            & 84.35 & 37.42 & 0.5762 \\
            \emph{Dual Decoder}
            & \textbf{0.9572} & \textbf{0.9812} & \textbf{0.9794}
            & \textbf{35.40} & \textbf{15.80} & \textbf{34.29} & \textbf{15.33}
            & \textbf{50.58} & \textbf{27.11} & \textbf{0.3943} \\
            \bottomrule
        \end{tabular}%
    }
\end{table*}

\end{document}